%% file: ex_article.tex
\documentclass[onefignum,onetabnum]{siamonline250211}

\input{ex_shared}
\usepackage{placeins}
\usepackage{xurl}
\newcommand{\PairRQSSplineReference}{durkan2019neural}
\newcommand{\PairRQSIntegratedArticle}{}

\ifpdf
\hypersetup{
  pdftitle={Diffeomorphic Neural Maps with Rational Quadratic Spline Couplings},
  pdfauthor={L.M.LUI, Z. XU, and D. ZHANG}
}
\fi

\siamexternaldocument{ex_supplement}{sections/ex_supplement_xr}

\begin{document}

\maketitle

% Front matter is separate from the scientific sections.
\input{sections/frontmatter}

% Unified introduction and related work.
\input{sections/introduction}

\input{sections/mathematical_background}

\input{sections/theory}

% Production image-pair architecture, with the accepted vector figures.
\input{methods_pairrqs_20261101/pairrqs_methods}

% Five-split ACDC comparisons, direct prediction and matched refinement.
\input{experiments_acdc_20261030/experiments_section}

% Concluding remarks and future directions.
\input{sections/conclusion}

\bibliographystyle{siamplain}
\bibliography{references,methods_pairrqs_20261101/methods_references,experiments_acdc_20261030/experiment_references}

\end{document}

%% file: ex_shared.tex
\usepackage{amsfonts}
\usepackage{mathrsfs}
\usepackage{graphicx}
\usepackage{float}
\usepackage{needspace}
\usepackage{epstopdf}
\usepackage{algorithmic}
\ifpdf
  \DeclareGraphicsExtensions{.eps,.pdf,.png,.jpg}
\else
  \DeclareGraphicsExtensions{.eps}
\fi

\usepackage{enumitem}
\setlist[enumerate]{leftmargin=.5in}
\setlist[itemize]{leftmargin=.5in}

\newsiamremark{remark}{Remark}
\newsiamremark{hypothesis}{Hypothesis}
\crefname{hypothesis}{Hypothesis}{Hypotheses}
\newsiamthm{claim}{Claim}
\newsiamremark{fact}{Fact}
\crefname{fact}{Fact}{Facts}

\headers{Rational Quadratic Spline Couplings}{L.M. Lui, Z. Xu and D. Zhang}
\title{Diffeomorphic Neural Maps with Rational Quadratic Spline Couplings}

\author{Lok Ming Lui\thanks{Department of Mathematics, The Chinese University of Hong Kong, Hong Kong, People's Republic of China
  (\email{lmlui@math.cuhk.edu.hk}).}
\and Zhehao Xu\thanks{Department of Mathematics, The Chinese University of Hong Kong, Hong Kong, People's Republic of China 
  (\email{1155141409@link.cuhk.edu.hk}).}
\and Daoping Zhang\thanks{School of Mathematical Sciences and LPMC, Nankai University, Tianjin 300071, People's Republic of China 
  (\email{daopingzhang@nankai.edu.cn}).}}

\usepackage{amsopn}

\newcommand{\Id}{\mathrm{Id}}
\newcommand{\norm}[1]{\left\lVert #1\right\rVert}
\newcommand{\supnorm}[1]{\norm{#1}_{\infty}}

\makeatletter
\long\def\theory@firstfield#1#2\@nil{#1}
\patchcmd{\cref@getref}
  {\expandafter\@firstoftwo#2}
  {\expandafter\theory@firstfield#2\@nil}{}{}

\long\def\siamxr@set#1#2#3{%
  \siamxr@@set{#1}{#2}#3{}{}{}{}\siamxr@end}
\long\def\siamxr@@set#1#2#3#4#5#6#7\siamxr@end{%
  \expandafter\xdef\csname r@#2\endcsname{%
    {\unexpanded{#3}}{\unexpanded{#4}}{\unexpanded{#5}}{}{}}}
\newcommand{\siamxr@cached}[2]{%
  \begingroup
  \long\def\siamxr@newlabel##1##2{\siamxr@set{#1}{##1}{##2}}%
  \let\newlabel\siamxr@newlabel
  \input{#2}%
  \endgroup
}
\newcommand{\siamexternaldocument}[2]{%
  \siamxr@cached{#1}{#2}%
}
\makeatother

\providecommand{\abs}[1]{\left\lvert #1\right\rvert}
\providecommand{\jointnorm}[1]{\norm{#1}_{1,*}}
\providecommand{\conenorm}[1]{\norm{#1}_{C^1}}
\providecommand{\R}{\mathbb{R}}
\providecommand{\N}{\mathbb{N}}
\providecommand{\fr}{\mathrm{fr}}
\providecommand{\rat}{\mathrm{rat}}

%% file: sections/frontmatter.tex
% REQUIRED
\begin{abstract}
Computing bijective and orientation-preserving coordinate mappings on bounded domains is a fundamental problem in image registration, geometric modeling, and scientific computing. However, designing continuous neural coordinate representations that guarantee global bijectivity and an exact inverse by construction, while maintaining rigorous derivative-level approximation power, remains challenging. In this paper, we develop a framework for continuous bijective neural coordinate maps on the unit square $\Omega=[0,1]^2$ by composing alternating monotone rational quadratic spline (RQS) couplings. In each coupling layer, a neural network takes only the passive coordinate (together with encoded image features in data-driven models) to predict the spline knots and positive knot slopes, whereas the active coordinate is transformed solely through the closed-form Gregory--Delbourgo rational spline, ensuring global side-preserving bijectivity and exact analytical inversion. Theoretically, we prove that finite-depth compositions of alternating RQS couplings approximate any orientation-preserving, side-preserving $C^2$ diffeomorphism of $\Omega$ to arbitrary accuracy in the $C^1(\Omega)$ norm, and establish a uniform depth bound over controlled diffeomorphism classes. We further extend the $C^1(\Omega)$ convergence analysis to passive-dependent moving knots, show that moving knots reduce the required single-layer bin count from $\Theta(\ell^{-1})$ to $O(1)$ relative to fixed input knots on localized deformations of width $O(\ell)$, and establish $C^1(\Omega)$ approximation guarantees when spline parameters are predicted by neural networks in both instance optimization and data-driven models. Building on this framework, we propose \emph{hyperRQS}, an image-conditioned continuous registration model driven by multiscale feature pyramids and modulated coordinate predictors. Numerical experiments on synthetic benchmarks and cardiac cine-MRI registration demonstrate the accuracy, analytical invertibility, and effectiveness of the proposed approach.
\end{abstract}

% REQUIRED

% REQUIRED

%% file: sections/introduction.tex
\section{Introduction}
\label{sec:introduction}\label{sec:related-work}

Computing bijective and orientation-preserving coordinate transformations $\Phi:\Omega\to\Omega$ on a bounded domain such as the unit square $\Omega=[0,1]^2$ is a central problem in deformable image registration, geometric modeling, and scientific computing. In many imaging and geometric applications, one aims to deform continuous signals without folding the underlying domain and to evaluate both forward and inverse correspondences reliably. Ideally, a neural coordinate representation for such mappings should possess four properties: (i)~continuous, grid-free evaluation at any spatial point in $\Omega$; (ii)~guaranteed global bijectivity with a positive Jacobian determinant and an exact closed-form inverse; (iii)~strong expressive power in the $C^1(\Omega)$ norm, because pointwise ($C^0$) accuracy alone cannot control local stretching, shearing, Jacobian determinants, or the stability of the inverse map, all of which are governed directly by the spatial Jacobian matrix $D\Phi$; and (iv)~flexibility to support both single-pair instance optimization and data-driven models trained across image datasets.

Classical registration methods enforce smooth bijectivity through continuous differential or geometric formulations, including variational elastic and orientation-preserving models~\cite{pairarchhaber2006,modersitzki2009fair,zhang20203d}, geodesic flows of diffeomorphisms in the large deformation diffeomorphic metric mapping (LDDMM) framework~\cite{beg2005computing,expavants2008}, exponential integration of stationary velocity fields~\cite{expvercauteren2009}, and quasiconformal mappings that prevent mesh folding directly by bounding the Beltrami coefficient~\cite{lam2014landmark,zhang2022unifying}. Although mathematically well founded, these approaches solve a separate numerical optimization problem on a discretized mesh or pixel grid for each input pair. Data-driven registration replaces per-pair optimization with a trained neural network~\cite{expqiu2018,expbalakrishnan2019,pairarchzhao2019,dalca2019unsupervised,expjia2022,expdou2023,chen2024deep}. Most deep registration architectures, however, remain tied to a fixed pixel grid: direct displacement predictors penalize spatial gradients or negative finite-difference determinants only softly and therefore cannot guarantee bijectivity, whereas discrete scaling-and-squaring velocity models~\cite{dalca2019unsupervised} and multi-stage cascades~\cite{pairarchzhao2019} repeatedly resample deformed arrays across integration steps, accumulating interpolation error and yielding only an approximate discrete inverse.

Coordinate-based multilayer perceptrons, commonly known as implicit neural representations (INRs), avoid fixed pixel grids by representing spatial signals or deformation fields directly as continuous functions of spatial coordinates through periodic activations or Fourier positional encodings~\cite{sitzmann2020implicit,tancik2020fourier}, and have recently been applied to deformable image registration~\cite{wolterink2022implicit}. Passing all spatial coordinates into an unconstrained network $\mathbf{x}\mapsto\mathbf{x}+\mathbf{u}_\theta(\mathbf{x})$, however, guarantees neither global bijectivity nor a positive Jacobian determinant. Enforcing invertibility via contractive residual blocks ($\operatorname{Lip}(\mathbf{u}_\theta)<1$), as in invertible residual networks~\cite{behrmann2019invertible}, restricts the deformation magnitude of each block and lacks a closed-form inverse, so inversion must rely on fixed-point iteration. Continuous-time flow models based on neural ordinary differential equations~\cite{chen2018neural} yield bijective mappings in principle, yet both forward evaluation and inversion require numerical ODE integration, which introduces time-discretization error and high computational cost.

Coupling-based invertible neural networks~\cite{dinh2014nice,dinh2016density,gomez2017reversible,jacobsen2018revnet}, widely adopted in normalizing flows and inverse problems~\cite{padmanabha2021solving,denker2021conditional}, provide an alternative with triangular Jacobians and single-pass exact inversion: each layer holds one coordinate passive while applying an invertible scalar update to the active coordinate conditioned on the passive one. Because additive and affine couplings are globally linear in the active variable, they cannot deform a bounded interval $[0,1]$ onto itself nonlinearly or concentrate resolution locally. Replacing the affine update with the monotone piecewise rational quadratic Hermite interpolant of Gregory and Delbourgo~\cite{gregory1982piecewise} (within the broader class of shape-preserving rational splines~\cite{delbourgo1985shape,piegl2012nurbs}), as introduced for density estimation in neural spline flows~\cite{durkan2019neural}, overcomes this restriction on bounded domains. In our coordinate representation, the active coordinate enters \emph{only} the analytical rational quadratic spline (RQS), while a neural network takes the passive coordinate (together with encoded image features in data-driven models) to predict the bin widths, bin heights, and positive knot slopes. Fixing the spline endpoints at $0$ and $1$ ensures that each coupling maps $\Omega=[0,1]^2$ bijectively onto itself and maps each side of $\Omega$ onto itself while allowing tangential sliding along the boundary. Moreover, its inverse is obtained in closed form by solving a scalar quadratic equation on the active bin, and at differentiable points its Jacobian determinant is strictly positive and given analytically by the product of the active spline derivatives.

Despite the empirical success of spline couplings in generative modeling, four fundamental mathematical questions remain open when using them to represent smooth diffeomorphisms on $\Omega=[0,1]^2$:
\begin{enumerate}[label=(\roman*)]
  \item \emph{Finite-depth $C^1(\Omega)$ approximation on the closed square:} Existing universality theorems for autoregressive and coupling flows~\cite{huang2018neural,teshima2020coupling} focus on distributional convergence or $L^p$ and compact-subset $C^0$ approximation on $\mathbb{R}^d$. Because $C^0$ proximity neither prevents Jacobian degeneration nor controls inverse stability for geometric coordinate transformations, it is natural to investigate whether finite compositions of side-preserving RQS couplings can approximate general orientation-preserving diffeomorphisms of $\Omega$ in the $C^1(\Omega)$ norm, what convergence rates hold, and whether a single common depth suffices over a controlled class of diffeomorphisms.
  \item \emph{Error bounds under moving input knots:} Classical error analyses for the rational quadratic splines of Gregory and Delbourgo~\cite{gregory1982piecewise} and related shape-preserving rational interpolants~\cite{delbourgo1985shape} study one-dimensional interpolation on a \emph{fixed} knot partition. In an RQS coupling layer, by contrast, the predicted bin widths vary with the passive coordinate $v$, so the input knots move continuously with $v$. Because differentiating with respect to $v$ also acts on the moving knot positions, deriving $C^1(\Omega)$ error upper bounds is substantially more delicate than on a fixed grid and has not been addressed in previous spline studies.
  \item \emph{Quantitative advantage of moving input knots:} When the output knots and knot slopes are already allowed to vary with $v$, it remains unclear how much moving input knots reduce the required number of bins compared with uniform or arbitrarily placed fixed input knots when representing localized deformations whose location shifts with $v$.
  \item \emph{From spline interpolation to neural parameter prediction:} Interpolation and neural prediction are two distinct problems. Classical spline theory estimates the approximation error when exact function values and derivatives are given at the knots, whereas in a neural coordinate model the spline parameters are predicted by a neural network from unconstrained outputs. Quantifying the overall $C^1(\Omega)$ error when exact interpolation is replaced by neural prediction across moving knot interfaces is considerably harder and remains unexplored.
\end{enumerate}

In the first part of this work, we address these four questions systematically. On uniform fixed partitions, we express each Gregory--Delbourgo rational segment as a cubic Hermite polynomial plus an explicit rational remainder. Combining this representation with side-preserving square isotopies~\cite{smale1959} and a local two-factor coordinate decomposition, we establish quantitative finite-depth $C^1(\Omega)$ convergence rates together with a uniform finite depth over diffeomorphism classes with bounded $C^2$ norm and a positive Jacobian lower bound. We next extend the analysis to $C^1$ moving input knots: by bounding the sensitivity of each rational segment to variations in its knot positions, we derive explicit conditions on the knot movement speed under which moving-knot compositions remain jointly $C^1(\Omega)$ and converge in $C^1(\Omega)$ at the same finite depth. Furthermore, for a family of narrow-band deformations of width $O(\ell)$ whose center shifts across $\Omega$ as $v$ varies, we prove that a single RQS layer with moving knots reaches a prescribed $C^1$ accuracy using $O(1)$ bins as $\ell\to 0$, whereas any layer with fixed input knots requires $\Theta(\ell^{-1})$ bins, an advantage confirmed by numerical fitting experiments. Finally, turning from interpolation to prediction, we prove that the spline decoder mapping unconstrained network outputs to RQS evaluations is jointly $C^1$ with Lipschitz first derivatives across moving knot interfaces, quantify how network prediction errors propagate through multi-layer compositions, and establish $C^1(\Omega)$ approximation guarantees for both instance optimization and data-driven models~\cite{hornik1990derivatives}.

In the second part of the paper, we build on this theoretical framework to propose \emph{hyperRQS}, an image-conditioned continuous registration network. Given a fixed and moving image pair, a multiscale residual pyramid and local correlation volumes construct a fused feature representation, from which spatial and axial pooling extract a global feature vector and passive-coordinate feature tracks. During coordinate evaluation, a feature-wise linearly modulated (FiLM)~\cite{pairarchperez2018} coordinate network combines the passive coordinate, its interpolated local track feature, and the global feature vector to predict the $25$ spline parameters of each eight-bin coupling across three outer registration updates of eight alternating layers each. Because consecutive updates are composed directly as continuous functions $\Phi_3=\delta_1\circ\delta_2\circ\delta_3$ rather than resampled displacement grids, rendering each warped image requires only a single bilinear interpolation from the original moving image, and the inverse map $\Phi_3^{-1}=\delta_3^{-1}\circ\delta_2^{-1}\circ\delta_1^{-1}$ is available analytically in closed form. Evaluated across five splits of the ACDC cardiac cine-MRI dataset~\cite{expbernard2018}, direct hyperRQS predictions consistently achieve higher overlap and lower boundary distances than both classical diffeomorphic methods (ANTs SyN~\cite{expavants2008} and diffeomorphic Demons~\cite{expvercauteren2009}) and learning-based methods (VoxelMorph~\cite{expbalakrishnan2019}, Siamese motion networks~\cite{expqiu2018}, GSMorph~\cite{expdou2023}, and VR-Net~\cite{expjia2022}), while maintaining strictly positive analytical Jacobian determinants across all $12.288$ million native grid evaluations. Moreover, hyperRQS retains the highest overlap and lowest aggregate surface distances after test-time refinement.

The remainder of the paper is organized as follows. \Cref{sec:background} reviews coupling-based invertible architectures and the monotone Gregory--Delbourgo rational quadratic spline. \Cref{sec:spline-approximation} develops uniform-grid and finite-depth $C^1(\Omega)$ approximation on the square, uniform common depth over controlled classes, and the $C^1(\Omega)$ convergence analysis for moving input knots. \Cref{sec:adaptive} establishes the $O(1)$-versus-$\Theta(\ell^{-1})$ bin-count comparison between moving and fixed input knots and reports synthetic fitting experiments. \Cref{sec:neural-theory} analyzes decoder regularity across moving interfaces, prediction-error propagation, and neural approximation guarantees for instance optimization and data-driven models. \Cref{sec:architecture} details the hyperRQS architecture and its unsupervised training objective, \cref{sec:exp-acdc} presents the cardiac MRI registration experiments, and \cref{sec:conclusion} concludes the paper. Explicit constant derivations, topological isotopy reductions, and additional technical proofs are provided in the Supplementary Material.

%% file: sections/mathematical_background.tex
\section{Mathematical Background}\label{sec:background}

This section briefly reviews two ingredients of our approach: invertible neural networks and the rational quadratic spline. The former provides the structural basis for constructing bijective maps, while the latter serves as the core building block in our network design.

\subsection{Invertible Neural Networks}\label{inn}

Invertible neural networks are architectures that implement bijective mappings between an input space and an output space of the same dimension. Their appealing properties—exact invertibility, efficient likelihood evaluation, and memory-efficient training—have made them popular in generative modelling, inverse problems, and medical imaging \cite{behrmann2019invertible,denker2021conditional,dinh2014nice,dinh2016density,gomez2017reversible,jacobsen2018revnet,padmanabha2021solving}.

A number of canonical constructions have been proposed in the literature. The NICE framework \cite{dinh2014nice} builds on coupling layers of the form
\begin{equation}
y_{1}=x_{1},\qquad y_{2}=x_{2}+\mathcal{F}(x_{1}),
\end{equation}
where the input variables are partitioned into two groups. The map is trivially invertible, but its Jacobian determinant is identically one, meaning the transformation is volume-preserving. To relax this constraint, Dinh et al.~\cite{dinh2016density} introduced an affine coupling layer
\begin{equation}
y_{1}=x_{1},\qquad y_{2}=x_{2}\odot\exp(\mathcal{F}(x_{1}))+\mathcal{G}(x_{1}),
\end{equation}
with $\odot$ the Hadamard product. The Jacobian determinant now depends on the input through the exponential factor, giving the model more expressive power.

% BEGIN coupling terminology bridge
In a coupling layer, the variables being updated are called the
\emph{active} variables; those retained unchanged are the \emph{passive}
variables. In the examples above, $x_2$ is active and $x_1$ is passive:
the transformation applied to $x_2$ depends on $x_1$, which remains
available when computing the inverse. Alternating the two roles allows
a composition of coupling layers to transform both coordinates.
% END coupling terminology bridge

Both of these layers update only one partition at a time. An alternative is the reversible block of Gomez et al.~\cite{gomez2017reversible}:
\begin{equation}
y_{1}=x_{1}+\mathcal{F}(x_{2}),\qquad y_{2}=x_{2}+\mathcal{G}(y_{1}),
\end{equation}
whose inverse can be computed in two closed-form steps:
\begin{equation}
x_{2}=y_{2}-\mathcal{G}(y_{1}),\qquad x_{1}=y_{1}-\mathcal{F}(x_{2}).
\end{equation}

A more general formulation is the invertible residual network \cite{behrmann2019invertible}, defined by $y=x+\mathcal{G}(x)$. Invertibility is enforced by constraining the Lipschitz constant of $\mathcal{G}$ to be strictly less than one. Unlike the previous examples, however, this form does not admit an explicit analytic inverse; recovering the input requires iterative numerical approximation.

\subsection{Rational Quadratic Splines}
\label{RQS}

A rational quadratic spline is a piecewise rational function with numerator
and denominator of degree at most two on each segment. We use the monotone
Hermite construction of Gregory and Delbourgo~\cite{gregory1982piecewise},
which is also used in neural spline flows~\cite{durkan2019neural}.
Positive interval increments and endpoint derivatives give a strictly
increasing interpolant with an analytically computable inverse. These
properties provide the scalar building block of our coordinate map.

We begin by examining a single rational quadratic segment on the interval $[a,b]$, where $a<b$. Let $f(x)$ be defined on $[a,b]$ and satisfy the Hermite interpolation conditions
\[
f(a)=y_a,\qquad f(b)=y_b,\qquad f'(a)=m_a,\qquad f'(b)=m_b,
\]
with $y_b>y_a$ and $m_a,m_b>0$. Define the normalized variables
\[
w=b-a,\qquad h=y_b-y_a,\qquad \delta=\frac{h}{w},\qquad 
\theta=\frac{x-a}{w}\in[0,1],
\]
and introduce the scaled function $g(\theta)=\bigl(f(x)-y_a\bigr)/h$. Under this change of variables, the Hermite conditions become
\[
g(0)=0,\qquad g(1)=1,\qquad g'(0)=\alpha,\qquad g'(1)=\beta,
\]
where $\alpha=m_a/\delta$ and $\beta=m_b/\delta$.

A general rational quadratic function has the form
\[
g(\theta)=\frac{N(\theta)}{Q(\theta)}=\frac{A\theta^2+B\theta+C}{D\theta^2+E\theta+F}.
\]
Since multiplying the numerator and denominator by the same nonzero constant leaves the function unchanged, there are five independent degrees of freedom. The four Hermite conditions above leave one free parameter. We fix the scale by $Q(0)=1$ and select the remaining parameter by $Q(1)=1$, obtaining the Gregory--Delbourgo interpolant \cite{gregory1982piecewise}:
\begin{equation}\label{pre:additionalcondition}
Q(0)=Q(1)=1.
\end{equation}
Solving the Hermite conditions with this denominator choice yields the closed-form expression
\[
g(\theta)=
\frac{\theta^2 + \alpha\,\theta(1-\theta)}
{1 + (\alpha+\beta-2)\,\theta(1-\theta)}.
\]
Returning to the original variables gives the rational quadratic interpolant
\begin{equation}\label{pre:sqr}
f(x)=y_a+h\,
\frac{\delta\theta^2 + m_a\,\theta(1-\theta)}
{\delta + (m_a+m_b-2\delta)\,\theta(1-\theta)},
\end{equation}
with $\theta=(x-a)/(b-a)$. This formula provides an explicit interpolant that respects the prescribed endpoint values and derivatives.

To verify monotonicity, we compute the derivative of the above expression:
\[
f'(x) = 
\frac{\delta^2\bigl[m_b\theta^2 + 2\delta\,\theta(1-\theta) + m_a(1-\theta)^2\bigr]}
{\bigl[\delta + (m_a+m_b-2\delta)\,\theta(1-\theta)\bigr]^2}.
\]
For $\theta\in[0,1]$, both numerator and denominator are strictly positive as long as $m_a,m_b,\delta>0$. Hence $f'(x)>0$ on the entire interval, so $f$ is strictly increasing and therefore bijective from $[a,b]$ to $[y_a,y_b]$.

In practice we work with a partition of the unit interval into $K$ segments. Let
\[
0=a_0<a_1<\cdots<a_K=1,\qquad 0=b_0<b_1<\cdots<b_K=1
\]
be the input and output knots, and let $d_i$ denote the derivative at the $i$-th knot. For the $i$-th segment $[a_i,a_{i+1}]$, we set
\[
w_i=a_{i+1}-a_i,\qquad h_i=b_{i+1}-b_i,\qquad \delta_i=h_i/w_i,
\]
with endpoint derivatives $m_a=d_i$ and $m_b=d_{i+1}$. Substituting these quantities into \cref{pre:sqr} defines the spline $\mathcal{R}:[0,1]\to[0,1]$. If all $w_i,h_i$ are positive and all $d_i$ are positive, then each segment is strictly increasing and the spline is continuous, hence globally bijective. Moreover, because each segment is a rational quadratic, given any $y\in[0,1]$ one can locate the corresponding segment and solve a quadratic equation to obtain $x=\mathcal{R}^{-1}(y)$ in closed form. These properties make the rational quadratic spline an ideal candidate for constructing differentiable monotone functions inside an invertible architecture.

% BEGIN scalar-to-coupling bridge
Replacing an affine active-coordinate update by a monotone spline gives
an RQS coupling~\cite{durkan2019neural}. In two dimensions the two
orientations are
\begin{equation}\label{eq:background-couplings}
 C_x(x,y)=\bigl(\mathcal S(x;y),y\bigr),\qquad
 C_y(x,y)=\bigl(x,\mathcal S(y;x)\bigr).
\end{equation}
For each fixed passive coordinate $v$, $\mathcal S(\,\cdot\,;v)$ is
a monotone scalar RQS on $[0,1]$. The passive coordinate determines its
knots and slopes; inversion retains that coordinate and solves the
corresponding scalar spline equation. If the spline endpoints are fixed
at 0 and 1, each coupling maps the square onto itself and preserves each
side as a set. Alternating $C_x$ and $C_y$ produces two-dimensional
deformations such as the composition in \cref{fig:pairarch-rqs}.
% END scalar-to-coupling bridge

\input{sections/rqs_illustration}

%% file: sections/rqs_illustration.tex
\begin{figure}[htb]
 \centering
 \includegraphics[width=\linewidth,keepaspectratio]{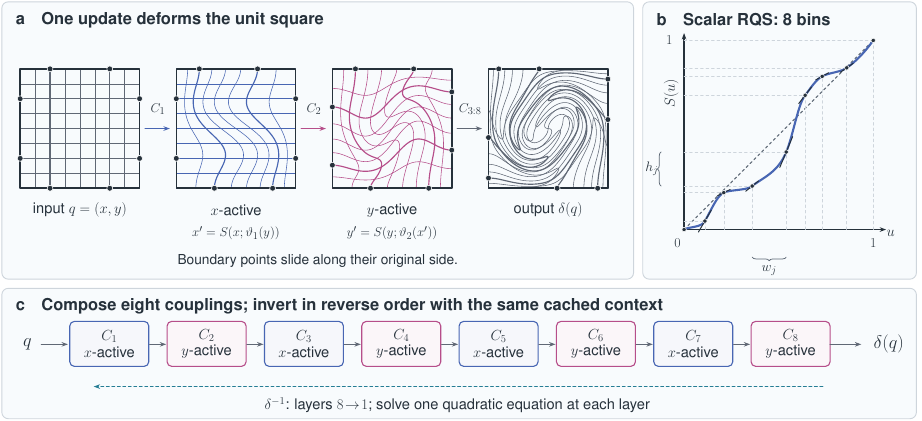}
 \caption{\textbf{RQS coordinate representation.} A constructed eight-coupling
 map twists a uniform grid into a vortex; marked grid endpoints slide along
 their original sides. Each layer uses a monotone eight-bin scalar spline.
 Inversion traverses the layers in reverse order and solves one scalar
 quadratic equation at each layer.}
 \label{fig:pairarch-rqs}
\end{figure}

% Constructed illustration, not a learned registration result.
\providecommand{\PairRQSFigurePath}{methods_pairrqs_20261101/diagrams/compact_reference/figures}
Figure~\ref{fig:pairarch-rqs} gives a constructed example: eight alternating
couplings turn a uniform grid into a vortex-like deformation while retaining
the square's sides. The marked endpoints follow the same composed map as
their coordinate lines.

%% file: sections/theory.tex
% Approximation theory, with explicit geometric definitions and transitions.
\section{Approximation by Spline Couplings}\label{sec:spline-approximation}

We establish the universal approximation property of alternating RQS
couplings for orientation-preserving deformations of the square that
preserve each side.

\subsection{Approximation by Uniform-Grid Spline Couplings}\label{sec:theory}

Write $I=[0,1]$ and $\Omega=I^2$. A scalar target is denoted by
$f(u,v)$, with active coordinate $u$ and passive coordinate $v$.
For $f\in C^1(\Omega)$, denote $\supnorm{f}:=\sup_{(u,v)\in\Omega}\abs{f(u,v)}$
and define the joint $C^1$ norm
\begin{equation}\label{eq:joint-norm}
 \jointnorm{f}
 :=\max\bigl\{\supnorm{f},\supnorm{f_u},\supnorm{f_v}\bigr\}.
\end{equation}
For vector maps $F\in C^1(\Omega;\R^2)$, equip $\R^2$ with the Euclidean
norm $\norm{\cdot}_2$ and $\R^{2\times2}$ with the induced spectral norm
$\norm{A}_2:=\sup_{\norm{\mathbf{w}}_2=1}\norm{A\mathbf{w}}_2$, and set
$\conenorm{F}:=\max\{\supnorm{F},\supnorm{DF}\}$. In particular, for
the active-first couplings $F(u,v)=(f(u,v),v)$ and $G(u,v)=(s(u,v),v)$
(and symmetrically with coordinates exchanged),
\[
 \supnorm{DG-DF}
 =\sup_{(u,v)\in\Omega}\sqrt{\abs{s_u-f_u}^2+\abs{s_v-f_v}^2}
 \leq\sqrt{2}\,\jointnorm{s-f},
\]
so $\conenorm{G-F}\leq\sqrt{2}\,\jointnorm{s-f}$. A map $F:\Omega\to\R^2$
belongs to $C^r(\Omega;\R^2)$ ($r\geq1$) if it admits a $C^r$ extension
to an open neighborhood of $\Omega$. A map $F:\Omega\to\Omega$ is
\emph{side-preserving} if it sends each of the four sides of
$\partial\Omega$ onto itself ($F(\{0\}\times I)=\{0\}\times I$,
$F(\{1\}\times I)=\{1\}\times I$, $F(I\times\{0\})=I\times\{0\}$,
$F(I\times\{1\})=I\times\{1\}$); in particular, its corners are fixed,
while tangential motion along the interior of each side is permitted.

\subsubsection{A local interpolation identity}

A scalar target $f:\Omega\to\R$ satisfies \emph{scalar admissibility} if
\begin{equation}\label{eq:scalar-admissibility}
 f(0,v)=0,\qquad f(1,v)=1,\qquad
 0<m\leq f_u(u,v)\leq M,\qquad (u,v)\in\Omega.
\end{equation}
Given strictly increasing input knots $0=a_0<a_1<\cdots<a_K=1$, the
\emph{exact-data RQS interpolant} of $f$ is the piecewise spline
\cref{pre:sqr} with output knots and slopes sampled directly from $f$:
\begin{equation}\label{eq:exact-data}
 b_i(v)=f(a_i,v),\qquad d_i(v)=f_u(a_i,v),\qquad i=0,\dots,K.
\end{equation}
On the uniform partition $a_i=i/K$, denote this spline by
$\mathcal{S}_K(u;v)$. The following local representation isolates the
rational correction to cubic Hermite interpolation~\cite{gregory1982piecewise}.

Evaluating the spline inside a single bin depends only on its two
endpoint locations, values, and slopes. To make this locality
explicit---and to accommodate moving endpoints later---let $\xi_-<\xi_+$
be independent endpoint variables in $I$ and write
$\mathcal{I}_f(u,v;\xi_-,\xi_+)$ for \cref{pre:sqr} evaluated with the
exact values $f(\xi_\pm,v)$ and active slopes $d_\pm=f_u(\xi_\pm,v)$. Set
\[
 w=\xi_+-\xi_->0,\quad \tau=\frac{u-\xi_-}{w}\in[0,1],\quad
 \delta=\frac{f(\xi_+,v)-f(\xi_-,v)}{w},\quad d_\pm=f_u(\xi_\pm,v),
\]
where $\tau$ denotes the normalized segment coordinate called $\theta$
in \cref{pre:sqr} (avoiding collision with network parameters).
Throughout, $\partial_v^{\fr}$ denotes the \emph{frozen-endpoint}
passive derivative holding $u$, $\xi_-$, and $\xi_+$ fixed; it is
distinct from differentiating an endpoint $\xi_\pm$ with $(u,v)$ held fixed.

\begin{proposition}[Hermite representation of a rational segment]
\label{prop:hermite}
Fix $v\in I$ and $0\leq\xi_-<\xi_+\leq1$, and assume $f(\cdot,v)$ is
differentiable on $[\xi_-,\xi_+]$ with $0<m\leq f_u(u,v)\leq M$ there.
Let $H_f(u,v;\xi_-,\xi_+)$ be the unique cubic Hermite polynomial in $u$
interpolating $f(\xi_\pm,v)$ and $d_\pm=f_u(\xi_\pm,v)$, and define
\[
 \begin{gathered}
  \kappa(\tau):=\tau(1-\tau),\qquad e_\pm:=d_\pm-\delta,\qquad
  E_\delta:=e_-+e_+,\\
  \psi_H(\tau):=e_-(1-\tau)-e_+\tau,\qquad
  D_{\rat}(\tau):=\delta+E_\delta\kappa(\tau).
 \end{gathered}
\]
Then $m\leq D_{\rat}(\tau)\leq M$ for all $\tau\in[0,1]$, and
\begin{equation}\label{eq:hermite-correction}
 H_f=f(\xi_-,v)+w\bigl(\delta\tau+\kappa(\tau)\psi_H(\tau)\bigr),\qquad
 \mathcal{I}_f-H_f=-\frac{wE_\delta\kappa(\tau)^2\psi_H(\tau)}{D_{\rat}(\tau)}.
\end{equation}
Consequently, exact-data RQS interpolation reproduces identically on
$[\xi_-,\xi_+]$ every quadratic polynomial $f(\cdot,v)$ satisfying
$0<m\leq f_u\leq M$.
\end{proposition}
\begin{proof}
Direct evaluation at $\tau=0,1$ and differentiation with
$\partial_u=w^{-1}\partial_\tau$ confirm that the right-hand side for
$H_f$ matches $f(\xi_\pm,v)$ and $d_\pm$, so uniqueness of cubic
Hermite interpolation identifies it as $H_f$. Subtracting the affine
interpolant $\ell_f:=f(\xi_-,v)+w\delta\tau$ from \cref{pre:sqr} gives
\[
 \mathcal{I}_f-\ell_f
 =\frac{w\delta\bigl[\delta\tau^2+d_-\kappa(\tau)-\tau(\delta+E_\delta\kappa(\tau))\bigr]}{D_{\rat}(\tau)}
 =\frac{w\delta\kappa(\tau)\psi_H(\tau)}{D_{\rat}(\tau)},
\]
since $\delta\tau(\tau-1)+d_-\kappa(\tau)-\tau(e_-+e_+)\kappa(\tau)=\kappa(\tau)\psi_H(\tau)$.
Subtracting $H_f-\ell_f=w\kappa(\tau)\psi_H(\tau)$ and using
$\delta-D_{\rat}(\tau)=-E_\delta\kappa(\tau)$ proves the correction
identity. Moreover, $D_{\rat}(\tau)=(1-2\kappa(\tau))\delta+\kappa(\tau)(d_-+d_+)$
is a convex combination (as $0\leq\kappa(\tau)\leq\tfrac14$) of quantities
in $[m,M]$ (using the mean value theorem for $\delta$), giving
$m\leq D_{\rat}(\tau)\leq M$. For a quadratic $f(\cdot,v)$,
$d_-+d_+=2\delta$ gives $E_\delta=0$, so $\mathcal{I}_f=H_f=f$.
\end{proof}

\subsubsection{Joint approximation on fixed partitions}

Approximating each one-dimensional spline also requires controlling how
it varies between neighboring passive slices. Indeed,
\[
 D\bigl(\mathcal{S}_K(u;v),v\bigr)=
 \begin{pmatrix}
  \partial_u\mathcal{S}_K&\partial_v\mathcal{S}_K\\
  0&1
 \end{pmatrix}.
\]
The active derivative controls stretching along a coordinate line; the
passive derivative controls how that line's transformation changes
across the square. Approximating the full coupling Jacobian therefore
requires both derivatives to be continuous across interfaces and to
converge uniformly, as measured by $\jointnorm{\cdot}$ in \cref{eq:joint-norm};
write
\[
 \norm{f}_{C^2}:=\max\bigl\{\supnorm{f},\supnorm{f_u},\supnorm{f_v},\supnorm{f_{uu}},\supnorm{f_{uv}},\supnorm{f_{vv}}\bigr\}.
\]

\begin{proposition}[Uniform-grid joint interpolation]\label{prop:uniform}
Suppose $f\in C^1(\Omega)$ has continuous $f_{uu}$ and $f_{uv}$ on
$\Omega$ and satisfies \cref{eq:scalar-admissibility}. Its exact-data
interpolant $\mathcal{S}_K$, defined by \cref{eq:exact-data} on $a_i=i/K$,
is jointly $C^1(\Omega)$ with $\partial_u\mathcal{S}_K>0$, maps $I\to I$
for each $v\in I$, and satisfies $\jointnorm{\mathcal{S}_K-f}\to0$.
If $\norm{f}_{C^2}\leq A$, then
\begin{equation}\label{eq:uniform-first-order}
 \jointnorm{\mathcal{S}_K-f}\leq C(m,M,A)K^{-1}.
\end{equation}
If $f\in C^5(\Omega)$, then for all $K\geq1$,
\begin{equation}\label{eq:uniform-rates}
 \supnorm{\mathcal{S}_K-f}\leq C_0K^{-4},\qquad
 \supnorm{\partial_u\mathcal{S}_K-f_u}\leq C_1K^{-3},\qquad
 \supnorm{\partial_v\mathcal{S}_K-f_v}\leq C_2K^{-4},
\end{equation}
where $C_0,C_1,C_2$ are independent of $K$.
\end{proposition}
\begin{proof}
Work first on one fixed bin $[\xi_-,\xi_+]$ of width $w$ with affine
interpolant $\ell_f=f(\xi_-,v)+w\delta\tau$. Because $\delta$ is the
integral average of $f_u$, we have $\abs{e_\pm}\leq\tfrac12 A_2w$, so
$\abs{\psi_H}=O(w)$, $\abs{E_\delta}=O(w)$ (with $A_2=\supnorm{f_{uu}}$).
From $\mathcal{I}_f-\ell_f=w\delta\kappa(\tau)\psi_H(\tau)/D_{\rat}(\tau)$
and $D_{\rat}\geq m$, the value difference is $O(w^2)$ and the active
derivative difference is $O(w)$. With fixed endpoints, $\tau$ is
independent of $v$, and continuity of $f_{uv}$ on closed $\Omega$
implies mixed-partial symmetry $f_{vu}=f_{uv}$ and
$\abs{\partial_v^{\fr}\delta},\abs{\partial_v^{\fr}d_\pm}\leq\supnorm{f_{uv}}$
(\cref{supp:fixed}), so $\partial_v^{\fr}(\mathcal{I}_f-\ell_f)=O(w)$
and $\abs{\partial_v^{\fr}\ell_f-f_v}\leq\tfrac12\supnorm{f_{uv}}w$.
These uniform bounds prove joint $C^1$ first-order convergence, with an
explicit constant $C(m,M,A)$ when $\norm{f}_{C^2}\leq A$; setting
$w=1/K$ gives \cref{eq:uniform-first-order}.

For $f\in C^5(\Omega)$, integrating $E_\delta=d_-+d_+-2\delta$ by parts
twice against $(z-\xi_-)(\xi_+-z)$ gives
\begin{equation}\label{eq:E-integral}
 E_\delta=\frac{1}{w}\int_{\xi_-}^{\xi_+}
 (z-\xi_-)(\xi_+-z)f_{uuu}(z,v)\,dz.
\end{equation}
Hence $E_\delta=O(w^2)$ while $\psi_H=O(w)$, and differentiating
\cref{eq:E-integral} with fixed endpoints gives
$\partial_v^{\fr}E_\delta=O(w^2)$, along with $\partial_v^{\fr}\psi_H=O(w)$
and $\partial_v^{\fr}D_{\rat}=O(1)$. The rational correction in
\cref{eq:hermite-correction} is therefore $O(w^4)$ in value, $O(w^3)$
in active derivative, and $O(w^4)$ in frozen-endpoint passive derivative.
Cubic Hermite interpolation has value error $O(w^4)$ and active derivative
error $O(w^3)$, while $\partial_v^{\fr}H_f$ is the cubic Hermite
interpolant of $f_v$, giving passive error $O(w^4)$. Combining the
Hermite and rational terms yields
\begin{equation}\label{eq:fixed-local-orders}
 \abs{\mathcal{I}_f-f}\leq Cw^4,\qquad
 \abs{\partial_u\mathcal{I}_f-f_u}\leq Cw^3,\qquad
 \abs{\partial_v^{\fr}\mathcal{I}_f-f_v}\leq Cw^4,
\end{equation}
with explicit constants recorded in \cref{supp:fixed}.

On $a_i=i/K$, extending the shared $C^1(I)$ traces $b_i,d_i$ affinely
across $v\in\{0,1\}$ and past $u\in\{0,1\}$ preserves positive denominators
on an open neighborhood of $\Omega$, while adjacent branches match in
$b_i(v)$, $d_i(v)$, and $\partial_v\mathcal{S}_K(a_i^\pm;v)=b_i'(v)=f_v(a_i,v)$.
Hence $\mathcal{S}_K\in C^1(\Omega)$, and setting $w=1/K$ in
\cref{eq:fixed-local-orders} proves \cref{eq:uniform-rates}.
\end{proof}

\subsubsection{From scalar interpolation to square deformations}

A \emph{side-preserving $C^r$ isotopy from $\Id$ to $F$} is a family
$\{F_t\}_{t\in I}$ of orientation-preserving, side-preserving $C^r$
diffeomorphisms of $\Omega$ such that $F_0=\Id$, $F_1=F$, and
$t\mapsto F_t$ is continuous as a curve $I\to C^r(\Omega;\R^2)$, where
$\norm{F}_{C^r(\Omega)}:=\max\{\conenorm{F},\max_{2\le\abs{\alpha}\le r}\supnorm{\partial^\alpha F}\}$.

\begin{lemma}[Existence of a side-preserving isotopy]
\label{lem:side-isotopy}
Every orientation-preserving, side-preserving $C^r$ diffeomorphism
$F:\Omega\to\Omega$, $r\geq2$, admits such an isotopy. The path can
be chosen $C^\infty$ (in particular $C^1$) as a curve $I\to C^r(\Omega;\R^2)$, with
\[
 \sup_{t\in I}\supnorm{\partial_t DF_t}<\infty,
 \qquad
 \sup_{t\in I}\supnorm{(DF_t)^{-1}}<\infty.
\]
If $F$ fixes $\partial\Omega$ pointwise, the path can do so as well.
\end{lemma}
\begin{proof}[Proof outline]
First approximate $F$ in $C^r(\Omega)$ by a smooth side-preserving
diffeomorphism $G$ via boundary-corrected mollification so closely that
the affine segment between them consists of diffeomorphisms. Two monotone
coordinate updates realize the four side maps of $G$ and connect to $\Id$
by interpolating their boundary traces, leaving a boundary-fixing
diffeomorphism. A collar deformation flattens it to $\Id$ on a boundary
neighborhood in $\Omega$, where Smale's unit-square isotopy
theorem~\cite[Theorem~4]{smale1959} applies directly. Concatenating
the four segments via a smooth flat-endpoint time reparameterization gives
the stated curve, and compactness of $I\times\Omega$ yields both uniform
bounds. Complete details are proved in \cref{supp:topology}.
\end{proof}

We next express any diffeomorphism satisfying $\partial_2H_2>0$ as a
composition of two monotone coordinate couplings, and apply this
decomposition to small time increments along the isotopy of
\cref{lem:side-isotopy}.

\begin{proposition}[Exact coordinate factorization]\label{prop:factorization}
Let $H=(H_1,H_2):\Omega\to\Omega$ be an orientation-preserving,
side-preserving $C^r$ diffeomorphism with $r\geq2$ and $\partial_2H_2>0$
on $\Omega$. Then $H=A\circ B$, where
\begin{equation}\label{eq:two-factor}
 B(x_1,x_2)=\bigl(x_1,H_2(x_1,x_2)\bigr),\qquad
 A(z_1,z_2)=\bigl(H_1(z_1,\chi(z_1,z_2)),z_2\bigr),
\end{equation}
and $\chi:\Omega\to I$ uniquely solves $H_2(z_1,\chi(z_1,z_2))=z_2$.
The scalar updates $\mathcal{S}_B(u;v):=H_2(v,u)$ and
$\mathcal{S}_A(u;v):=H_1(u,\chi(u,v))$ belong to $C^r(\Omega)$, fix
their active endpoints ($0$ and $1$), and have strictly positive active
derivatives:
\[
 \partial_u\mathcal{S}_B(u;v)=\partial_2H_2(v,u)>0,\qquad
 \partial_u\mathcal{S}_A(u;v)=\partial_1A_1(u,v)
 =\left(\frac{\det DH}{\partial_2H_2}\right)\circ B^{-1}(u,v)>0.
\]
\end{proposition}
\begin{proof}
For each $x_1\in I$, side preservation gives $H_2(x_1,0)=0$ and
$H_2(x_1,1)=1$, and $\partial_2H_2>0$ supplies the unique inverse $\chi$
such that $B^{-1}(z_1,z_2)=(z_1,\chi(z_1,z_2))$; inverse extension on a
neighborhood of $\Omega$ (\cref{supp:inverse-extension}) gives
$\chi\in C^r(\Omega)$. Substituting $B(x_1,x_2)$ into $A$ recovers $H$,
while $H_1(0,x_2)=0$ and $H_1(1,x_2)=1$ give the active endpoints of
$\mathcal{S}_A$. Differentiating $H_2(z_1,\chi(z_1,z_2))=z_2$ with
respect to $z_1$ gives $\partial_1\chi=-(\partial_1H_2/\partial_2H_2)\circ B^{-1}$,
whence
\[
 \partial_1A_1
 =\left(\partial_1H_1-\frac{\partial_2H_1\,\partial_1H_2}{\partial_2H_2}\right)\circ B^{-1}
 =\left(\frac{\det DH}{\partial_2H_2}\right)\circ B^{-1}>0.
\]
\end{proof}

\begin{corollary}[Finite alternating coordinate decomposition]
\label{cor:alternating-factorization}
Every orientation-preserving, side-preserving $C^r$ diffeomorphism
$F:\Omega\to\Omega$ with $r\geq2$ admits a finite alternating decomposition
\[
 F=A_N\circ B_N\circ\cdots\circ A_1\circ B_1,
\]
where each $B_\nu$ updates $x_2$ and each $A_\nu$ updates $x_1$, and every
scalar update $\mathcal{S}_{B,\nu},\mathcal{S}_{A,\nu}\in C^r(\Omega)$
fixes its active endpoints ($0$ and $1$) and has strictly positive active
derivative on $\Omega$.
\end{corollary}
\begin{proof}
Take $\{F_t\}_{t\in I}$ from \cref{lem:side-isotopy} and set
$\Lambda:=\sup_{t\in I}\supnorm{(DF_t)^{-1}}<\infty$. Uniform continuity
of $t\mapsto DF_t$ yields $0=t_0<t_1<\cdots<t_N=1$ with
$\supnorm{DF_{t_\nu}-DF_{t_{\nu-1}}}<1/(2\Lambda)$. For each increment
$H_\nu:=F_{t_\nu}\circ F_{t_{\nu-1}}^{-1}$, writing $\mathbf{x}=F_{t_{\nu-1}}^{-1}(\mathbf{z})$
gives $DH_\nu(\mathbf{z})-I_2=[DF_{t_\nu}(\mathbf{x})-DF_{t_{\nu-1}}(\mathbf{x})][DF_{t_{\nu-1}}(\mathbf{x})]^{-1}$,
so $\supnorm{DH_\nu-I_2}<\tfrac12$ and in particular
$\partial_2(H_\nu)_2>\tfrac12>0$ on $\Omega$. \Cref{prop:factorization}
therefore factors $H_\nu=A_\nu\circ B_\nu$, and telescoping
$H_N\circ\cdots\circ H_1=F_1\circ F_0^{-1}=F$ completes the proof.
\end{proof}

It remains to propagate scalar interpolation errors through these
factors. The following lemma separates errors in each layer from errors
caused by evaluating subsequent layers at perturbed intermediate points.

\begin{lemma}[Error propagation through a finite composition]
\label{lem:composition}
Let $F_j,G_j\in C^1(\Omega;\Omega)$, $j=1,\dots,L$, with $DF_j$
Lipschitz, satisfy
\[
 \supnorm{G_j-F_j}\leq e_0,\quad
 \supnorm{DG_j-DF_j}\leq e_1,\quad
 \supnorm{DF_j}\leq B,\quad \operatorname{Lip}(DF_j)\leq H.
\]
Write $F=F_L\circ\cdots\circ F_1$, $G=G_L\circ\cdots\circ G_1$, and
$C=\max\{1,B+e_1\}$. Then for $L\geq2$ (and with only the $L e_0, L e_1$
terms for $L=1$),
\begin{align}
 \supnorm{G-F}&\leq Le_0C^{L-1},\nonumber\\
 \supnorm{DG-DF}&\leq Le_1C^{L-1}
       +\frac{L(L-1)}{2}He_0C^{2L-3}.
 \label{eq:composition-bound}
\end{align}
(More generally, when $DF_j$ is only uniformly continuous with common
modulus $\omega_F$, the quadratic term $\tfrac{L(L-1)}{2}He_0C^{2L-3}$
is replaced by $C^{L-1}\sum_{j=2}^L\omega_F((j-1)e_0C^{j-2})$.)
\end{lemma}
\begin{proof}
Set $F^{(j)}:=F_j\circ\cdots\circ F_1$ and $G^{(j)}:=G_j\circ\cdots\circ G_1$,
with errors $a_j:=\supnorm{G^{(j)}-F^{(j)}}$ and $b_j:=\supnorm{DG^{(j)}-DF^{(j)}}$
($a_0=b_0=0$). Since $\supnorm{DF_j}\le C$ and $\supnorm{DG_j}\le B+e_1\le C$,
inserting $F_j(G^{(j-1)})$ gives $a_j\leq e_0+Ca_{j-1}$, whence
$a_j\leq je_0C^{j-1}$ by induction (as $C\geq1$). For Jacobians, the
chain rule gives $\norm{DF^{(j-1)}}_2\le C^{j-1}$ and
\[
 b_j\leq C b_{j-1}+\bigl(e_1+\omega_F(a_{j-1})\bigr)C^{j-1},
\]
so unrolling yields
$b_L\leq Le_1C^{L-1}+C^{L-1}\sum_{j=2}^L\omega_F((j-1)e_0C^{j-2})$.
Under $\operatorname{Lip}(DF_j)\leq H$, using $\omega_F(t)\leq Ht$ and
$C^{L+j-3}\le C^{2L-3}$ proves \cref{eq:composition-bound}.
\end{proof}

\begin{theorem}[Finite-depth approximation on the square]\label{thm:square}
Let $F:\Omega\to\Omega$ be an orientation-preserving, side-preserving
$C^2$ diffeomorphism. There exist a finite even integer $L=L(F)=2N\ge2$
(independent of $K$) and a sequence $\{G_K\}_{K\geq1}$ of compositions of
$L$ alternating RQS coupling layers on $\Omega$, each having $K$ uniform
input bins per layer, such that
\[
 \conenorm{G_K-F}\longrightarrow0\qquad\text{as }K\to\infty.
\]
For every $K\geq1$, $G_K:\Omega\to\Omega$ is an orientation-preserving,
side-preserving $C^1$ diffeomorphism with $\det DG_K>0$ on $\Omega$, and
$G_K^{-1}$ is given explicitly by reverse-order composition of the
layerwise analytic inverses. If $F$ is a $C^5$ diffeomorphism, the same
construction satisfies
\begin{equation}\label{eq:square-rates}
 \supnorm{G_K-F}\leq C_{\mathrm{sq},0}K^{-4},\qquad
 \supnorm{DG_K-DF}\leq C_{\mathrm{sq},1}K^{-3},\qquad\forall\,K\geq1,
\end{equation}
where $L$ and $C_{\mathrm{sq},0},C_{\mathrm{sq},1}$ are independent of $K$.
\end{theorem}
\begin{proof}
Use \cref{cor:alternating-factorization} ($r=2$, or $r=5$ when $F\in C^5$)
to write $F=F_L\circ\cdots\circ F_1$ with $L=2N\ge2$ fixed scalar factors
$\mathcal{S}_j\in C^r(\Omega)$. By compactness of $\Omega$, they share
common admissibility bounds $0<m_*\leq\partial_u\mathcal{S}_j\leq M_*<\infty$
and bounded $\norm{\mathcal{S}_j}_{C^2}\le A_*$, while $\supnorm{DF_j}\le B$
and $\operatorname{Lip}(DF_j)\le H$ hold uniformly across $j=1,\dots,L$.
Interpolating each $\mathcal{S}_j$ with $K$ uniform bins via
\cref{prop:uniform} yields $C^1$ self-maps $G_{j,K}$ satisfying
$\det DG_K = \prod_{j=1}^L\partial_u\mathcal{S}_{j,K}>0$ and explicit
reverse-order analytic inversion via \cref{eq:background-couplings} and
\cref{RQS}. Combining \cref{eq:uniform-first-order}
with the $\sqrt{2}$ triangular bound gives uniform upper bounds
$\bar{e}_0(K)=C(m_*,M_*,A_*)K^{-1}$ and $\bar{e}_1(K)=\sqrt{2}\bar{e}_0(K)$
with $C(K)=\max\{1,B+\bar{e}_1(K)\}$ uniformly bounded, so
\cref{lem:composition} yields $\conenorm{G_K-F}\to0$. When $F\in C^5$,
\cref{eq:uniform-rates} supplies upper bounds $\bar{e}_0^{(5)}(K)=\widetilde{C}_0K^{-4}$
and $\bar{e}_1^{(5)}(K)=\widetilde{C}_1K^{-3}$ (absorbing $K^{-4}\le K^{-3}$),
and substitution into \cref{eq:composition-bound} proves \cref{eq:square-rates}.
\end{proof}

\subsubsection{A common depth for a controlled target class}\label{sec:common-depth}

The depth in \cref{thm:square} may depend on the target. Uniform
geometric control allows a single fixed depth to serve an entire class.
For $F\in C^2(\Omega;\R^2)$, write $\norm{D^2 F(\mathbf{x})}_2$ for the
spectral operator norm of the bilinear map $D^2F(\mathbf{x})[\mathbf{w},\tilde{\mathbf{w}}]$,
and set
\[
 \norm{F}_{C^2_{\mathrm{op}}(\Omega)}
 :=\max\bigl\{\supnorm{F},\supnorm{DF},\supnorm{D^2F}\bigr\}
\]
(for scalar $f\in C^2(\Omega)$, this dominates the coordinatewise norm
$\norm{f}_{C^2}$ of \cref{prop:uniform}).

\begin{theorem}[Common finite depth]\label{thm:common-depth}
Fix $M<\infty$ and $m>0$. Let $\mathcal{D}_{M,m}$ consist of all
orientation-preserving, side-preserving $C^2$ diffeomorphisms
$F:\Omega\to\Omega$ satisfying
\[
 \norm{F}_{C^2_{\mathrm{op}}(\Omega)}\leq M,\qquad
 \det DF(\mathbf{x})\geq m>0\qquad\forall\,\mathbf{x}\in\Omega.
\]
There exist a finite even integer $L_*=L_*(M,m)\ge2$ and a constant
$C_*=C_*(M,m)<\infty$ such that every $F\in\mathcal{D}_{M,m}$ admits
an alternating $C^2$ coordinate factorization $F=F_{L_*}\circ\cdots\circ F_1$
of depth $L_*$ (padding shorter factorizations with identity coupling
pairs), and its exact-data uniform-bin RQS approximation $G_{F,K}$, of
depth $L_*$ with $K$ uniform bins per layer, satisfies
\begin{equation}\label{eq:class-uniform-approximation}
 \sup_{F\in\mathcal{D}_{M,m}}
 \conenorm{G_{F,K}-F}\leq C_*K^{-1}\qquad\forall\,K\geq1.
\end{equation}
\end{theorem}
\begin{proof}
Assume $\mathcal{D}_{M,m}\neq\emptyset$ (otherwise \cref{eq:class-uniform-approximation}
is vacuous); since $F(1,1)=(1,1)$, we have $M\geq\sqrt{2}>0$.
At any $\mathbf{x}\in\Omega$, the singular values $\sigma_1\ge\sigma_2>0$
of $DF(\mathbf{x})$ satisfy $\sigma_1\le M$ and $\sigma_1\sigma_2=\det DF(\mathbf{x})\ge m$,
whence
\[
 \supnorm{(DF)^{-1}}
 =\sup_{\mathbf{x}\in\Omega}\frac{\sigma_1}{\sigma_1\sigma_2}
 \le\frac{M}{m}.
\]
Because $\supnorm{F},\supnorm{DF},\supnorm{D^2F}\le M$, Arzel\`a--Ascoli
makes $\mathcal{D}_{M,m}$ totally bounded in $\conenorm{\cdot}$: for
$\delta_{\mathrm{net}}:=m/(4M)$, finitely many representatives
$F^{(1)},\dots,F^{(N_{\mathrm{net}})}\in\mathcal{D}_{M,m}$ cover
$\mathcal{D}_{M,m}$ by $C^1$ balls of radius $\delta_{\mathrm{net}}$.

For any $F\in\mathcal{D}_{M,m}$, pick $F^{(p)}$ with
$\conenorm{F-F^{(p)}}<\delta_{\mathrm{net}}$ and set
$U:=F\circ(F^{(p)})^{-1}$. At $\mathbf{z}=F^{(p)}(\mathbf{x})$,
\[
 DU(\mathbf{z})-I_2
 =\bigl[DF(\mathbf{x})-DF^{(p)}(\mathbf{x})\bigr]\bigl[DF^{(p)}(\mathbf{x})\bigr]^{-1},
 \qquad \supnorm{DU-I_2}<\delta_{\mathrm{net}}\frac{M}{m}=\frac{1}{4}.
\]
Thus $\tfrac34\le\partial_2U_2\le\tfrac54$ and
$\det DU=(\det DF/\det DF^{(p)})\circ(F^{(p)})^{-1}\ge m/M^2$, so
\cref{prop:factorization} decomposes $U=A_U\circ B_U$. Differentiating
$F^{(p)}\circ(F^{(p)})^{-1}=\Id$ gives
$\supnorm{D^2((F^{(p)})^{-1})}\le (M/m)^3 M = M^4/m^3$, which yields a
class-uniform bound on $\norm{U}_{C^2_{\mathrm{op}}(\Omega)}$; since
$B_U(x_1,x_2)=(x_1,U_2(x_1,x_2))$ satisfies $\det DB_U=\partial_2U_2\ge\tfrac34$
and $\supnorm{DB_U}<\tfrac54$, differentiating $B_U\circ B_U^{-1}=\Id$
uniformly bounds $\chi_U$ and both scalar updates $\mathcal{S}_{B_U},\mathcal{S}_{A_U}$
in $C^2$, while $\partial_u\mathcal{S}_{B_U}\ge\tfrac34$ and
$\partial_u\mathcal{S}_{A_U}=(\det DU/\partial_2U_2)\circ B_U^{-1}\ge 4m/(5M^2)$.

By \cref{cor:alternating-factorization}, each of the finitely many
representatives $F^{(p)}$ admits an alternating factorization of even
length $L_p$. Setting $L_*:=\max_{1\le p\le N_{\mathrm{net}}}L_p+2$,
writing $F=(A_U\circ B_U)\circ F^{(p)}$, and padding with identity
coupling pairs $(\Id_x\circ\Id_y)$ preserves strict alternation and yields
$L_*$ layers with uniform bounds $0<m_{\mathrm{act}}\le\partial_u\mathcal{S}_j\le M_{\mathrm{act}}<\infty$,
$\norm{\mathcal{S}_j}_{C^2}\le A_*$, $\supnorm{DF_j}\le B_*$, and
$\operatorname{Lip}(DF_j)\le H_*$ depending only on $(M,m)$. By
\cref{eq:uniform-first-order} and the $\sqrt{2}$ triangular bound, each
factor satisfies $\supnorm{G_{j,K}-F_j}\le\bar{e}_0(K):=C(m_{\mathrm{act}},M_{\mathrm{act}},A_*)K^{-1}$
and $\supnorm{DG_{j,K}-DF_j}\le\bar{e}_1(K):=\sqrt{2}\,\bar{e}_0(K)$
with $C(K)=\max\{1,B_*+\bar{e}_1(K)\}$ uniformly bounded for all $K\ge1$.
Substituting these upper bounds into \cref{lem:composition} proves
\cref{eq:class-uniform-approximation}.
\end{proof}

The same coupling depth and bin count therefore attain any prescribed
$C^1$ accuracy throughout $\mathcal{D}_{M,m}$: it suffices to take
$K\geq C_*/\varepsilon$ for error at most $\varepsilon$.

\subsection{Joint Approximation on Moving Partitions}\label{sec:moving}

We now keep the coordinate factorization from \cref{sec:theory} and
allow the scalar input partition $0=a_0(v)<a_1(v)<\cdots<a_K(v)=1$
($a_i\in C^1(I)$) to vary with the passive coordinate $v\in I$. For a
target $f(u,v)$ with continuous $f_u$, define bin widths $w_i(v):=a_{i+1}(v)-a_i(v)>0$
and moving exact-data traces
\[
 b_i(v):=f\bigl(a_i(v),v\bigr),\qquad
 d_i(v):=f_u\bigl(a_i(v),v\bigr),\qquad i=0,\dots,K,\quad v\in I,
\]
together with heights $h_i(v):=b_{i+1}(v)-b_i(v)$ and secant slopes
$\delta_i(v):=h_i(v)/w_i(v)$. On each bin $[a_i(v),a_{i+1}(v)]$,
\[
 \mathcal{S}_K(u;v)=\mathcal{I}_f\bigl(u,v;a_i(v),a_{i+1}(v)\bigr),
\]
so \cref{prop:hermite} applies without changing the interpolation
formula. Allowing $a_i(v)$ to move introduces curved interfaces
$u=a_i(v)$ and extra motion terms in $\partial_v\mathcal{S}_K$:
differentiating directly through $\tau=(u-a_i(v))/w_i(v)$ at fixed $u$
would expose a factor $\partial_v\tau=-w_i(v)^{-1}[(1-\tau)a_i'(v)+\tau a_{i+1}'(v)]$.
Splitting $\partial_v\mathcal{S}_K$ via physical-endpoint derivatives
instead encapsulates the $w_i$ cancellation directly inside
$\partial_{\xi_\pm}\mathcal{I}_f$.

\subsubsection{Interface matching and endpoint sensitivity}

\begin{proposition}[Matching derivatives at moving knots]\label{prop:interfaces}
Fix $K\ge1$. Suppose $a_i,b_i,d_i\in C^1(I)$ ($0\le i\le K$) satisfy
$0=a_0(v)<a_1(v)<\cdots<a_K(v)=1$, strictly positive widths $w_i(v)>0$
and heights $h_i(v)>0$ ($0\le i<K$), and strictly positive slopes $d_i(v)>0$
($0\le i\le K$) for all $v\in I$. Then the assembled spline $\mathcal{S}_K$
is jointly $C^1(\Omega)$ with $\partial_u\mathcal{S}_K>0$, and when
$K\ge2$, at every interior knot $i\in\{1,\dots,K-1\}$ and every $v\in I$,
\begin{equation}\label{eq:interface-trace}
 \partial_v\mathcal{S}_K\bigl(a_i(v);v\bigr)=b_i'(v)-d_i(v)a_i'(v).
\end{equation}
For the moving exact data of any $f\in C^1(\Omega)$ with $b_i,d_i\in C^1(I)$
(in particular, whenever $f_{uu}$ and $f_{uv}$ are continuous on $\Omega$),
this trace equals $f_v(a_i(v),v)$.
\end{proposition}
\begin{proof}
Extend $a_i,b_i,d_i$ affinely in $C^1(\R)$ across $v=0$ and $v=1$;
by compactness, the extended parameters $\tilde{w}_i,\tilde{h}_i>0$ ($0\le i<K$)
and $\tilde{d}_i>0$ ($0\le i\le K$) stay strictly positive for $v\in[-\varepsilon_K,1+\varepsilon_K]$
($\varepsilon_K>0$). On each closed extended bin strip
$\widetilde{\mathcal{B}}_\ell:=\{(u,v)\in\R\times[-\varepsilon_K,1+\varepsilon_K]:\tilde{a}_\ell(v)\le u\le\tilde{a}_{\ell+1}(v)\}$
($0\le\ell<K$), the normalized coordinate lies in $[0,1]$, so the rational
denominator of branch $\ell$ is strictly positive on compact $\widetilde{\mathcal{B}}_\ell$
and therefore stays strictly positive on an open neighborhood $\mathcal{U}_\ell\subset\R^2$
of $\widetilde{\mathcal{B}}_\ell$, defining a $C^1$ extension $\widetilde{\mathcal{S}}_K^{(\ell)}$ on $\mathcal{U}_\ell$.
For $K=1$, $\mathcal{U}_0\supset\Omega$ and \cref{eq:interface-trace} holds vacuously.
For $K\ge2$, fix an interior knot $i\in\{1,\dots,K-1\}$. On the open neighborhood
$\mathcal{U}_{i-1}\cap\mathcal{U}_i$ of the interface curve
$\{(u,v):v\in[-\varepsilon_K,1+\varepsilon_K],\,u=\tilde{a}_i(v)\}$, both adjacent
extended branches $\widetilde{\mathcal{S}}_K^{(i-1)}$ and $\widetilde{\mathcal{S}}_K^{(i)}$
are $C^1$ and share the value $\tilde{b}_i(v)$ and active derivative $\tilde{d}_i(v)$ along $u=\tilde{a}_i(v)$. Differentiating
$\widetilde{\mathcal{S}}_K^{(\ell)}(\tilde{a}_i(v),v)=\tilde{b}_i(v)$
($\ell\in\{i-1,i\}$) with respect to $v$ gives
\[
 \tilde{d}_i(v)\tilde{a}_i'(v)
 +\partial_v\widetilde{\mathcal{S}}_K^{(\ell)}\bigl(\tilde{a}_i(v),v\bigr)
 =\tilde{b}_i'(v),
\]
proving \cref{eq:interface-trace} for both branches. Hence at each point
$(u_0,v_0)=(\tilde{a}_i(v_0),v_0)$, both branches share the exact same
tangent plane $T(u,v):=\tilde{b}_i(v_0)+\tilde{d}_i(v_0)(u-u_0)+[\tilde{b}_i'(v_0)-\tilde{d}_i(v_0)\tilde{a}_i'(v_0)](v-v_0)$,
so $\abs{\widetilde{\mathcal{S}}_K(u,v)-T(u,v)}\le\max_{\ell\in\{i-1,i\}}\abs{\widetilde{\mathcal{S}}_K^{(\ell)}(u,v)-T(u,v)}=o(\abs{u-u_0}+\abs{v-v_0})$
and the gradients match continuously across the interface, giving
$\mathcal{S}_K\in C^1(\Omega)$. Finally, differentiating $b_i(v)=f(a_i(v),v)$
via the chain rule gives $b_i'(v)=d_i(v)a_i'(v)+f_v(a_i(v),v)$, so
\cref{eq:interface-trace} equals $f_v(a_i(v),v)$ (and $d_i\in C^1(I)$
follows directly from uniform continuity of $f_{uu},f_{uv}$ on compact
$\Omega$).
\end{proof}

On any open bin interior $a_i(v)<u<a_{i+1}(v)$, holding physical $u$
fixed and applying the multivariable chain rule to
$\mathcal{S}_K(u;v)=\mathcal{I}_f(u,v;a_i(v),a_{i+1}(v))$ yields
\begin{equation}\label{eq:moving-chain}
 \partial_v\mathcal{S}_K
 =\partial_v^{\fr}\mathcal{I}_f
 +a_i'(v)\partial_{\xi_-}\mathcal{I}_f
 +a_{i+1}'(v)\partial_{\xi_+}\mathcal{I}_f,
\end{equation}
evaluated at $(u,v;a_i(v),a_{i+1}(v))$. Here $\partial_v^{\fr}\mathcal{I}_f$
holds $(u,\xi_-,\xi_+)$ fixed (already bounded in \cref{prop:uniform,supp:fixed}),
while $\partial_{\xi_-}\mathcal{I}_f$ and $\partial_{\xi_+}\mathcal{I}_f$
hold $(u,v)$ and the opposite endpoint fixed.

\begin{lemma}[Hermite endpoint identity]\label{lem:hermite-endpoint}
Fix $v\in I$ and $0\le\xi_-<\xi_+\le1$ with $w=\xi_+-\xi_->0$, and
assume $f(\cdot,v)\in C^2([\xi_-,\xi_+])$. Holding $u\in[\xi_-,\xi_+]$,
$v$, and the opposite endpoint fixed, with $\tau=(u-\xi_-)/w\in[0,1]$,
\begin{align}
 \partial_{\xi_-}H_f
 &=w\tau(1-\tau)^2\bigl(f_{uu}(\xi_-,v)-\partial_u^2H_f(\xi_-)\bigr),\nonumber\\
 \partial_{\xi_+}H_f
 &=-w\tau^2(1-\tau)\bigl(f_{uu}(\xi_+,v)-\partial_u^2H_f(\xi_+)\bigr).
 \label{eq:hermite-endpoint}
\end{align}
\end{lemma}
\begin{proof}
Extend $f(\cdot,v)$ outside $[\xi_-,\xi_+]$ by its second-order Taylor
polynomials at $\xi_\pm$ so that $f(\cdot,v)\in C^2(\R)$ without altering
values or derivatives through order two on $[\xi_-,\xi_+]$, and view
$H_f(\cdot,v;\xi_-,\xi_+)$ as a cubic polynomial on $\R$. Holding $u,v,\xi_+$
fixed and differentiating the four Hermite conditions with respect to
$\xi_-$ shows that the cubic $P_-(u):=\partial_{\xi_-}H_f$ satisfies
$P_-(\xi_+)=P_-'(\xi_+)=P_-(\xi_-)=0$ (using $\partial_u H_f(\xi_-)=f_u(\xi_-,v)$
for $P_-(\xi_-)=0$), while differentiating $\partial_u H_f(\xi_-,v;\xi_-,\xi_+)=f_u(\xi_-,v)$
gives $\partial_u^2H_f(\xi_-)+P_-'(\xi_-)=f_{uu}(\xi_-,v)$, hence
$P_-'(\xi_-)=f_{uu}(\xi_-,v)-\partial_u^2H_f(\xi_-)$. Since $w\tau(1-\tau)^2$
vanishes at $\tau=0,1$ and has $u$-derivative $1$ at $\tau=0$ and $0$ at
$\tau=1$, cubic Hermite uniqueness gives the first identity in
\cref{eq:hermite-endpoint}. The second follows symmetrically at $\xi_+$
using $-w\tau^2(1-\tau)$.
\end{proof}

When $f_{uu}$ is continuous on $\Omega$ with active-coordinate modulus
of continuity $\omega_2(t)$, representing $\partial_u^2 H_f(\xi_\pm)$
as weighted averages of $f_{uu}$ gives $\abs{\partial_{\xi_\pm}H_f}\le\tfrac{20}{81}w\omega_2(w)$,
sharpening to $\tfrac{7}{81}A_4 w^3$ when $\partial_u^j f$ ($j\le4$) are
continuous. Splitting the rational remainder $R_{\rat}:=\mathcal{I}_f-H_f=-wE_\delta Q_H/D_{\rat}$
into fixed-$\tau$ and implicit-$\tau$ pieces cancels $\abs{\tau_{\xi_\pm}}\le w^{-1}$
against the prefactor $w$ and yields
\begin{equation}\label{eq:endpoint-orders}
 \abs{\partial_{\xi_\pm}\mathcal{I}_f}\leq Cw\omega_2(w),
 \qquad
 \abs{\partial_{\xi_\pm}\mathcal{I}_f}\leq Cw^3\quad
 \bigl(\partial_u^jf\in C^0(\Omega),\;j\le4\bigr);
\end{equation}
complete derivations with explicit constants appear in \cref{supp:endpoints}.
To measure mesh fineness and knot motion simultaneously, define
\begin{equation}\label{eq:mesh-motion}
 \Delta_K:=\max_{0\le i<K}\max_{v\in I}w_i(v),\qquad
 V_i(v):=\abs{a_i'(v)}+\abs{a_{i+1}'(v)}
\end{equation}
(note $a_0'=a_K'=0$ since $a_0\equiv0,a_K\equiv1$).

\subsubsection{Joint interpolation with a motion budget}

\begin{theorem}[Moving-partition joint interpolation]\label{thm:joint}
Suppose $f\in C^1(\Omega)$ has continuous $f_{uu}$ and $f_{uv}$ on
$\Omega$ and satisfies \cref{eq:scalar-admissibility}, and let
$\omega_2(t):=\sup\{\abs{f_{uu}(u,v)-f_{uu}(\tilde{u},v)}:\abs{u-\tilde{u}}\le t\}$.
For any $K\ge1$ and any strictly ordered $C^1(I)$ partition $0=a_0(v)<\cdots<a_K(v)=1$,
the exact-data spline $\mathcal{S}_K$ is jointly $C^1(\Omega)$ with
$\partial_u\mathcal{S}_K>0$, maps $I\to I$ for each $v\in I$, and satisfies:
\begin{enumerate}[label=(\alph*)]
 \item There exist a constant $C>0$ and a nondecreasing function
 $\Psi:(0,1]\to[0,\infty)$ with $\Psi(t)\to0$ as $t\downarrow0$, depending
 only on $f$ and $m$ (independent of $K$ and $\{a_i\}$), such that
 \begin{equation}\label{eq:joint-low}
  \jointnorm{\mathcal{S}_K-f}
  \leq\Psi(\Delta_K)
       +C\max_{0\le i<K}\max_{v\in I}w_i(v)\,\omega_2\bigl(w_i(v)\bigr)\,V_i(v).
 \end{equation}
 \item If $f\in C^5(\Omega)$, constants $C_0,C_1,C_2,C_3>0$ independent
 of $K$ and $\{a_i\}$ yield
 \begin{align}
  \supnorm{\mathcal{S}_K-f}&\leq C_0\Delta_K^4,\label{eq:joint-value}\\
  \supnorm{\partial_u\mathcal{S}_K-f_u}&\leq C_1\Delta_K^3,\label{eq:joint-active}\\
  \supnorm{\partial_v\mathcal{S}_K-f_v}
  &\leq C_2\Delta_K^4+C_3\max_{0\le i<K}\max_{v\in I}w_i(v)^3V_i(v).
  \label{eq:joint-passive}
 \end{align}
\end{enumerate}
\end{theorem}
\begin{proof}
Because $f\in C^1(\Omega)$ with $f_{uu},f_{uv}\in C^0(\Omega)$ and
$0<m\le f_u\le M$, \cref{prop:interfaces} gives $\mathcal{S}_K\in C^1(\Omega)$
with $\partial_u\mathcal{S}_K>0$, exact traces at $u=a_i(v)$, and
$\mathcal{S}_K(\cdot;v):I\to I$ bijectively. On each bin interior
$a_i(v)<u<a_{i+1}(v)$, \cref{supp:fixed} controls the value, active
derivative, and frozen-endpoint passive error $\abs{\partial_v^{\fr}\mathcal{I}_f-f_v}$
uniformly by a partition-independent function $\Psi(\Delta_K)\to0$ in~(a)
and by $C_0\Delta_K^4$, $C_1\Delta_K^3$, and $C_2\Delta_K^4$ in~(b).
Substituting \cref{eq:endpoint-orders} (with explicit constants from
\cref{supp:endpoints}) into \cref{eq:moving-chain} adds the endpoint-motion
term $C w_i(v)\omega_2(w_i(v))V_i(v)$ in~(a) and $C_3 w_i(v)^3V_i(v)$ in~(b).
Taking suprema over all bins and $v\in I$ (and noting exactness on
interfaces) proves \cref{eq:joint-low,eq:joint-value,eq:joint-active,eq:joint-passive}.
\end{proof}

In \cref{eq:joint-low,eq:joint-passive}, the second term---the
\emph{motion term} $M_{\mathrm{low}}(K):=C\max_{i,v}w_i\omega_2(w_i)V_i$
(respectively $M_{\mathrm{high}}(K):=C_3\max_{i,v}w_i^3V_i$)---vanishes
for static knots and pairs $w_i(v)$ directly with the local knot speed
$V_i(v)$. For a concrete smooth moving partition, set $t_i=i/K$ and fix
$0<\eta<1$ and $\kappa_{\mathrm{knot}}>0$ (distinct from the Hermite
bubble $\kappa(\tau)$): the $\tanh$ knots
\begin{equation}\label{eq:tanh-moving-knots}
 a_i(v)=t_i+\eta t_i(1-t_i)
        \tanh\!\bigl(\kappa_{\mathrm{knot}}(v-\tfrac12)\bigr)
\end{equation}
keep $a_0=0$ and $a_K=1$, with widths and speeds obeying
\[
 \frac{1-\eta}{K}\leq w_i(v)\leq\frac{1+\eta}{K},\qquad
 a_i'(v)=\eta\kappa_{\mathrm{knot}}t_i(1-t_i)
         \operatorname{sech}^2\!\bigl(\kappa_{\mathrm{knot}}(v-\tfrac12)\bigr),
 \qquad \abs{a_i'}\leq\frac{\eta\kappa_{\mathrm{knot}}}{4}.
\]
Thus $\Delta_K=O(K^{-1})$ and $V_i\leq\eta\kappa_{\mathrm{knot}}/2$, so
$M_{\mathrm{low}}(K)\to0$ and, for $f\in C^5(\Omega)$, \cref{eq:joint-value,eq:joint-active,eq:joint-passive}
give value error $O(K^{-4})$ and both first-derivative errors $O(K^{-3})$.

More generally, \cref{eq:joint-low} guarantees $\jointnorm{\mathcal{S}_K-f}\to0$
whenever $\Delta_K\to0$ and $M_{\mathrm{low}}(K)\to0$, requiring neither
a uniform minimum bin width nor a uniform bound on $V_i$. When $f_{uu}$
is uniformly $\alpha$-H\"older in $u$, $\max_{i,v}w_i^{1+\alpha}V_i\to0$
suffices; on quasi-uniform meshes with $w_i\leq C/K$ and growing speeds
$V_i\leq CK^\beta$, this holds for $\beta<1+\alpha$, relaxing to
$\beta<3$ for $f\in C^5(\Omega)$. If instead $V_i\leq Cw_i$, the passive
derivative retains the full $O(\Delta_K^4)$ rate of a fixed partition.

\subsubsection{The same finite depth with moving bins}

The extra scalar motion error propagates through the exact same
composition argument as the uniform-grid error, without re-decomposing
the target map $F$.

\begin{corollary}[Moving partitions at fixed depth]\label{cor:moving-square}
Fix an alternating $C^2$ factorization $F=F_L\circ\cdots\circ F_1$ ($L=2N\ge2$)
as in \cref{cor:alternating-factorization} (or \cref{prop:factorization}
when $N=1$), with scalar updates $f_j\in C^2(\Omega)$ ($j=1,\dots,L$),
and interpolate each $f_j$ on strictly ordered $C^1(I)$ moving input
knots $a_{j,i,K}(v)$. Write
\[
 \Delta_K=\max_{j,i,v}w_{j,i,K}(v),\qquad
 V_{j,i,K}(v)=\abs{a'_{j,i,K}(v)}+\abs{a'_{j,i+1,K}(v)},
\]
and let $\omega_{2,j}$ be the active-coordinate modulus of continuity
of $(f_j)_{uu}$. If
\[
 \Delta_K\to0,\qquad
 \max_{j,i,v}w_{j,i,K}(v)\omega_{2,j}\bigl(w_{j,i,K}(v)\bigr)V_{j,i,K}(v)\to0
 \qquad\text{as }K\to\infty,
\]
then the depth-$L$ RQS compositions $G_K$ are $C^1$ side-preserving
diffeomorphisms satisfying $\det DG_K>0$, explicit layerwise analytic
inverses, and $\conenorm{G_K-F}\to0$. If, in addition, all fixed factorization
factors satisfy $f_j\in C^5(\Omega)$ ($j=1,\dots,L$; arranged beforehand
via \cref{cor:alternating-factorization} with $r=5$ when $F$ is $C^5$),
then both $\Delta_K\to0$ and
\[
 \Gamma_K:=\max_{j,i,v}w_{j,i,K}(v)^3 V_{j,i,K}(v)\to0
\]
suffice to give, for all sufficiently large $K$,
\begin{equation}\label{eq:moving-square}
 \supnorm{G_K-F}\leq C\Delta_K^4,\qquad
 \supnorm{DG_K-DF}\leq C(\Delta_K^3+\Gamma_K),
\end{equation}
with $C$ independent of $K$.
\end{corollary}
\begin{proof}
Apply \cref{thm:joint} to each of the $L$ fixed factors $f_j$ (which share
common admissibility bounds $0<m_*\le\partial_uf_j\le M_*$ and uniform
layer constants $\supnorm{DF_j}\le B$, $\operatorname{Lip}(DF_j)\le H$).
Writing $e_0(K):=\max_j\supnorm{G_{j,K}-F_j}$ and
$e_1(K):=\max_j\supnorm{DG_{j,K}-DF_j}$, the $\sqrt{2}$ triangular bound
gives $e_0(K),e_1(K)\to0$ in~(a), while in~(b) we obtain
$e_0(K)\le\widetilde{C}_0\Delta_K^4$ and
$e_1(K)\le\widetilde{C}_1\Delta_K^3+\widetilde{C}_3\Gamma_K$ (absorbing
$\Delta_K^4\le\Delta_K^3$ for $\Delta_K\le1$). In both cases $e_1(K)$
remains bounded for large $K$, keeping
$C_{\mathrm{comp}}(K):=\max\{1,B+e_1(K)\}$ uniformly bounded; substituting
into \cref{lem:composition} proves both claims.
\end{proof}

For a nonuniform partition, $K\to\infty$ alone does not force $\Delta_K\to0$;
the conditions $\Delta_K\to0$ and $\Gamma_K\to0$ address mesh fineness and
motion sensitivity separately. The next section determines when moving
partitions genuinely reduce the required bin budget $K$ compared with
static partitions.

\input{sections/movable_bins}

\Needspace{14\baselineskip}
\section{Conditional Neural Realization}\label{sec:neural-theory}

In the preceding sections, the spline coefficients were taken directly from a
known target map (such as exact interpolation data at the knots); in a neural
representation, by contrast, those coefficients are \emph{predicted} from the
passive coordinate (and any condition code) rather than interpolated. Here we
show that neural coefficient predictors retain the $C^1(\Omega)$ approximation
property: we first decode unconstrained network outputs smoothly into the
strict open interior of the monotone spline parameter domain, and then transfer
prediction errors in both logit values and passive derivatives across moving
interfaces and finite compositions.

\subsection{Admissible coefficients and a smooth spline decoder}

For a spline with $K\ge1$ bins, collect its unconstrained coefficients
into the raw vector
\begin{equation}\label{eq:raw-vector}
 \mathbf{r}=(\boldsymbol{\ell}^w,\boldsymbol{\ell}^h,\boldsymbol{\ell}^d)\in\R^{3K+1},
 \qquad
 \begin{cases}
  \boldsymbol{\ell}^w=(\ell_0^w,\dots,\ell_{K-1}^w),\\
  \boldsymbol{\ell}^h=(\ell_0^h,\dots,\ell_{K-1}^h),\\
  \boldsymbol{\ell}^d=(\ell_0^d,\dots,\ell_K^d),
 \end{cases}
\end{equation}
consisting of $K$ raw widths, $K$ raw heights, and $K+1$ raw knot slopes
(so eight bins require $25$ outputs; here $\mathbf{r}$ is the predictor
output, not its weights). Given fixed \emph{admissible bounds}
\begin{equation}\label{eq:decoder-bounds}
 0\leq\epsilon_w,\epsilon_h<1/K,
 \qquad 0<d_{\min}<1<d_{\max},
\end{equation}
and $s_{\mathrm{offset}}:=\log\frac{1-d_{\min}}{d_{\max}-1}$, the raw
components are decoded smoothly ($C^\infty$) into bin widths, heights,
and slopes via
\begin{equation}\label{eq:spline-decoder}
 \begin{aligned}
  w_i(\mathbf{r})&=\epsilon_w+(1-K\epsilon_w)\operatorname{softmax}(\boldsymbol{\ell}^w)_i,
  &&(0\le i<K),\\
  h_i(\mathbf{r})&=\epsilon_h+(1-K\epsilon_h)\operatorname{softmax}(\boldsymbol{\ell}^h)_i,
  &&(0\le i<K),\\
  d_i(\mathbf{r})&=d_{\min}+(d_{\max}-d_{\min})\sigma(\ell_i^d+s_{\mathrm{offset}}),
  &&(0\le i\le K),
 \end{aligned}
\end{equation}
where $\sigma(t)=(1+e^{-t})^{-1}$ and $\operatorname{softmax}(\boldsymbol{\ell})_i=e^{\ell_i}/\sum_{m=0}^{K-1}e^{\ell_m}$.
Every decoded vector satisfies $w_i>\epsilon_w$, $h_i>\epsilon_h$,
$d_{\min}<d_i<d_{\max}$, and $\sum_{i=0}^{K-1}w_i=\sum_{i=0}^{K-1}h_i=1$
(for $K=1$, the single-element softmax equals $1$, so $w_0=h_0=1>\epsilon_w,\epsilon_h$);
moreover, $\mathbf{r}=\mathbf{0}$ decodes to $w_i=h_i=1/K$ and $d_i=1$,
reproducing $\Id_I$. Input and output knots are the cumulative sums
$a_i(\mathbf{r})=\sum_{m<i}w_m(\mathbf{r})$ and $b_i(\mathbf{r})=\sum_{m<i}h_m(\mathbf{r})$.

\begin{proposition}[Finite logits for interior coefficient families]
\label{prop:inverse-logits}
Fix $K\ge1$ and admissible bounds \cref{eq:decoder-bounds}. Suppose
$w_i,h_i,d_i\in C^1(I)$ satisfy $\sum_{i=0}^{K-1}w_i=\sum_{i=0}^{K-1}h_i=1$
and the strict inequalities $w_i(v)>\epsilon_w$, $h_i(v)>\epsilon_h$
($0\le i<K$), and $d_{\min}<d_i(v)<d_{\max}$ ($0\le i\le K$) for all
$v\in I$. Then they are decoded identically by a bounded $C^1(I;\R^{3K+1})$
raw vector $\mathbf{r}(v)=(\boldsymbol{\ell}^w(v),\boldsymbol{\ell}^h(v),\boldsymbol{\ell}^d(v))$:
\begin{equation}\label{eq:inverse-logits}
 \begin{aligned}
  \ell_i^w&=\log\frac{w_i-\epsilon_w}{1-K\epsilon_w},&
  \ell_i^h&=\log\frac{h_i-\epsilon_h}{1-K\epsilon_h},&
  \ell_i^d&=\log\frac{d_i-d_{\min}}{d_{\max}-d_i}-s_{\mathrm{offset}}.
 \end{aligned}
\end{equation}
\end{proposition}
\begin{proof}
Since $1-K\epsilon_w>0$ and $\sum_{i=0}^{K-1}(w_i-\epsilon_w)=1-K\epsilon_w$,
$\sum_{i=0}^{K-1}e^{\ell_i^w}=1$, so $\operatorname{softmax}(\boldsymbol{\ell}^w)_i=(w_i-\epsilon_w)/(1-K\epsilon_w)$
and \cref{eq:spline-decoder} recovers $w_i$ (including $w_0=1$ when $K=1$,
giving $\ell_0^w=0$). Symmetrically, \cref{eq:spline-decoder} recovers $h_i$,
and $\sigma(\ell_i^d+s_{\mathrm{offset}})=(d_i-d_{\min})/(d_{\max}-d_{\min})$
recovers $d_i$. Because $I$ is compact and the strict inequalities hold
throughout $I$, the arguments of the logarithms stay uniformly bounded away
from zero, so $\mathbf{r}\in C^1(I;\R^{3K+1})$ is bounded with bounded
$\mathbf{r}'$.
\end{proof}

Write $\mathscr{R}(u;\mathbf{r})$ for the scalar RQS obtained by decoding
$\mathbf{r}$ via \cref{eq:spline-decoder} and evaluating \cref{pre:sqr} at
$u\in I$; thus $\mathcal{S}(u;v)=\mathscr{R}(u;\mathbf{r}(v))$. Varying
$\mathbf{r}$ moves both the rational segments and the bin interfaces
$u=a_i(\mathbf{r})$ ($1\le i<K$). Controlling coefficient-prediction errors
requires matching values and full gradients across these moving interfaces.

\begin{lemma}[Regularity of the complete decoder]\label{lem:decoder}
Fix $K\ge1$ and admissible bounds \cref{eq:decoder-bounds}. For every
$B\in(0,\infty)$, the complete decoder $\mathscr{R}(u;\mathbf{r})$ is
jointly $C^1$ in $(u,\mathbf{r})$ and has Lipschitz first derivative
$\mathbf{G}:=(\partial_u\mathscr{R},D_{\mathbf{r}}\mathscr{R})$ on the
compact box $\mathcal{K}_B:=I\times[-B,B]^{3K+1}$. When $K\ge2$, let
$\mathscr{R}^-$ and $\mathscr{R}^+$ denote the left and right rational
branches meeting at an interior interface $(a_i(\mathbf{r}),\mathbf{r})$
($1\le i<K$). There,
\begin{equation}\label{eq:decoder-trace}
 \begin{aligned}
  \mathscr{R}^-&=\mathscr{R}^+=b_i(\mathbf{r}),\\
  \partial_u\mathscr{R}^-&=\partial_u\mathscr{R}^+=d_i(\mathbf{r}),\\
  D_{\mathbf{r}}\mathscr{R}^-&=D_{\mathbf{r}}\mathscr{R}^+
                =D_{\mathbf{r}}b_i(\mathbf{r})-d_i(\mathbf{r})D_{\mathbf{r}}a_i(\mathbf{r}).
 \end{aligned}
\end{equation}
\end{lemma}
\begin{proof}
On the compact set $[-B,B]^{3K+1}$, \cref{eq:spline-decoder} yields positive
lower bounds $w_i(\mathbf{r})\ge w_{\min}(B)>0$,
$h_i(\mathbf{r})\ge h_{\min}(B)>0$, and $d_i(\mathbf{r})>d_{\min}>0$; hence
each branch denominator satisfies
\[
 D_{\rat,i}(\tau_i;\mathbf{r})
 \ge\min\{\delta_i(\mathbf{r}),d_i(\mathbf{r}),d_{i+1}(\mathbf{r})\}
 \ge\min\{h_{\min}(B),d_{\min}\}>0
\]
on $\tau_i\in[0,1]$. Hence each branch $\mathscr{R}_i$ extends smoothly
($C^\infty$) to an open neighborhood $\mathcal{U}_i\subset\R\times\R^{3K+1}$
of $\mathcal{B}_i:=\{(u,\mathbf{r})\in\mathcal{K}_B:a_i(\mathbf{r})\le u\le a_{i+1}(\mathbf{r})\}$
with bounded second derivatives on $\mathcal{U}_i$ (taking $\mathcal{U}_0$
containing $I\times[-B,B]^4$ directly when $K=1$, where there are no
interior interfaces).

For $K\ge2$, at $(a_i(\mathbf{r}),\mathbf{r})$ ($1\le i<K$), the Hermite
conditions give the first two lines of \cref{eq:decoder-trace}.
Differentiating $\mathscr{R}^\pm(a_i(\mathbf{r});\mathbf{r})=b_i(\mathbf{r})$
with respect to $\mathbf{r}$ yields
$D_{\mathbf{r}}\mathscr{R}^\pm+\partial_u\mathscr{R}^\pm\,D_{\mathbf{r}}a_i=D_{\mathbf{r}}b_i$,
and substituting $\partial_u\mathscr{R}^\pm=d_i$ proves the third identity
of \cref{eq:decoder-trace}. Both branches therefore share the exact same
value and full gradient on each interface, so $\mathscr{R}\in C^1(\mathcal{K}_B)$
and $\mathbf{G}=(\partial_u\mathscr{R},D_{\mathbf{r}}\mathscr{R})$ is
continuous on $\mathcal{K}_B$.

To prove that $\mathbf{G}$ is Lipschitz on the convex box $\mathcal{K}_B$,
set $\mathbf{G}_i:=(\partial_u\mathscr{R}_i,D_{\mathbf{r}}\mathscr{R}_i)$ on
$\mathcal{U}_i$ and $L_B:=\max_{0\le i<K}\sup_{\mathcal{U}_i}\norm{D\mathbf{G}_i}_{\mathrm{op}}<\infty$.
For any $\mathbf{z},\mathbf{z}'\in\mathcal{K}_B$, parameterize the segment
$\gamma(t):=(1-t)\mathbf{z}+t\mathbf{z}'\in\mathcal{K}_B$ ($t\in I$) and
put $g(t):=\mathbf{G}(\gamma(t))$. For any $t\in[0,1)$, since
$w_i(\mathbf{r})\ge w_{\min}(B)>0$, $\gamma(t)$ meets at most one interior
interface: either $\gamma(t)$ lies away from all interfaces, so
$[\gamma(t),\gamma(t+h)]\subset\mathcal{B}_i\cap\mathcal{U}_i$ for small
$h>0$; or $\gamma(t)\in\mathcal{B}_{i-1}\cap\mathcal{B}_i$, so
$[\gamma(t),\gamma(t+h)]$ lies in a convex ball in
$\mathcal{U}_{i-1}\cap\mathcal{U}_i$ while $\gamma(t+h)\in\mathcal{B}_{i-1}\cup\mathcal{B}_i$.
Because $\mathbf{G}_{i-1}(\gamma(t))=\mathbf{G}_i(\gamma(t))=g(t)$ by
\cref{eq:decoder-trace}, both endpoint values $g(t)$ and $g(t+h)$ are given
by the same smooth extension $\mathbf{G}_m$ ($m\in\{i-1,i\}$), and applying
the mean value theorem to $\mathbf{G}_m$ on the convex ball containing
$[\gamma(t),\gamma(t+h)]\subset\mathcal{U}_m$ gives
$\norm{g(t+h)-g(t)}_2\le L_B\norm{\mathbf{z}'-\mathbf{z}}_2 h$ for
all small $h>0$. For any $\varepsilon>0$ and $M_\varepsilon:=L_B\norm{\mathbf{z}'-\mathbf{z}}_2+\varepsilon$,
set $t_*:=\sup\{t\in I:\norm{g(s)-g(0)}_2\le M_\varepsilon s\;\forall\,s\in[0,t]\}$.
Continuity of $g$ implies the bound holds on $[0,t_*]$; if $t_*<1$, the
local bound at $t_*$ would extend it to $t_*+h$, a contradiction. Thus
$t_*=1$; setting $s=1$ and letting $\varepsilon\downarrow0$ gives
$\norm{\mathbf{G}(\mathbf{z}')-\mathbf{G}(\mathbf{z})}_2\le L_B\norm{\mathbf{z}'-\mathbf{z}}_2$.
\end{proof}

\subsection{Propagation of coefficient-prediction error}

We measure raw vectors $\mathbf{r}\in\R^{3K+1}$ with $\norm{\mathbf{r}}_\infty:=\max_m\abs{r_m}$
and decoder gradients $D_{\mathbf{r}}\mathscr{R}\in\R^{1\times(3K+1)}$ with
the dual norm $\norm{D_{\mathbf{r}}\mathscr{R}}_1:=\sum_m\abs{\partial_{r_m}\mathscr{R}}$.

\begin{proposition}[Complete-logit stability]\label{prop:logit}
Fix $K\ge1$, admissible bounds \cref{eq:decoder-bounds}, and a radius
$B\in(0,\infty)$. By \cref{lem:decoder}, the constants
$M_B:=\sup_{\mathcal{K}_B}\norm{D_{\mathbf{r}}\mathscr{R}}_1$ and
\[
 H_B:=\sup_{\substack{u\in I\\ \mathbf{r}\ne\widetilde{\mathbf{r}}\in[-B,B]^{3K+1}}}
 \frac{\max\bigl\{\abs{\partial_u\mathscr{R}(u;\widetilde{\mathbf{r}})-\partial_u\mathscr{R}(u;\mathbf{r})},\;\norm{D_{\mathbf{r}}\mathscr{R}(u;\widetilde{\mathbf{r}})-D_{\mathbf{r}}\mathscr{R}(u;\mathbf{r})}_1\bigr\}}{\norm{\widetilde{\mathbf{r}}-\mathbf{r}}_\infty}
\]
are finite and depend only on $K$, $B$, and \cref{eq:decoder-bounds}.
For any predictors $\mathbf{r},\widetilde{\mathbf{r}}\in C^1(I;[-B,B]^{3K+1})$,
the decoded splines $\mathcal{S}(u;v):=\mathscr{R}(u;\mathbf{r}(v))$ and
$\widetilde{\mathcal{S}}(u;v):=\mathscr{R}(u;\widetilde{\mathbf{r}}(v))$
belong to $C^1(\Omega)$ and satisfy
\begin{align}
 \supnorm{\widetilde{\mathcal{S}}-\mathcal{S}}&\leq M_B\delta_0,
 &\supnorm{\partial_u\widetilde{\mathcal{S}}-\partial_u\mathcal{S}}
 &\leq H_B\delta_0,\label{eq:logit-first}\\
 \supnorm{\partial_v\widetilde{\mathcal{S}}-\partial_v\mathcal{S}}
 &\leq H_B\supnorm{\mathbf{r}'}\delta_0+M_B\delta_1,
 &&\label{eq:logit-passive}
\end{align}
where we set
\[
 \delta_0:=\sup_{v\in I}\norm{\widetilde{\mathbf{r}}(v)-\mathbf{r}(v)}_\infty,\qquad
 \delta_1:=\sup_{v\in I}\norm{\widetilde{\mathbf{r}}'(v)-\mathbf{r}'(v)}_\infty,\qquad
 \supnorm{\mathbf{r}'}:=\sup_{v\in I}\norm{\mathbf{r}'(v)}_\infty.
\]
\end{proposition}
\begin{proof}
By \cref{lem:decoder}, $\mathcal{S},\widetilde{\mathcal{S}}\in C^1(\Omega)$.
Integrating $D_{\mathbf{r}}\mathscr{R}$ along the segment from $\mathbf{r}(v)$
to $\widetilde{\mathbf{r}}(v)$ in $[-B,B]^{3K+1}$ and pairing
$\norm{\cdot}_1$ with $\norm{\cdot}_\infty$ yields the value bound in
\cref{eq:logit-first}, while the definition of $H_B$ gives the active
derivative bound. For the passive derivative, the chain rule gives
\[
 \partial_v\widetilde{\mathcal{S}}-\partial_v\mathcal{S}
 =\bigl[D_{\mathbf{r}}\mathscr{R}(u;\widetilde{\mathbf{r}})
        -D_{\mathbf{r}}\mathscr{R}(u;\mathbf{r})\bigr]\mathbf{r}'
  +D_{\mathbf{r}}\mathscr{R}(u;\widetilde{\mathbf{r}})(\widetilde{\mathbf{r}}'-\mathbf{r}'),
\]
and pairing $\norm{\cdot}_1$ with $\norm{\cdot}_\infty$ in both terms
proves \cref{eq:logit-passive}.
\end{proof}

Combining \cref{prop:logit} with any target $f\in C^1(\Omega)$ and
$K$-bin interpolant $\mathcal{S}_K(u;v)=\mathscr{R}(u;\mathbf{r}(v))$
yields the interpolation--prediction split
\begin{equation}\label{eq:interpolation-predictor-split}
 \jointnorm{\widetilde{\mathcal{S}}_K-f}
 \leq \jointnorm{\mathcal{S}_K-f}
       +\bigl[M_B+H_B(1+\supnorm{\mathbf{r}'})\bigr]\delta_0
       +M_B\delta_1.
\end{equation}
Thus approximating logit values controls map values and active
derivatives, while controlling the full joint $C^1$ error additionally
requires approximating the passive logit derivative $\mathbf{r}'(v)$.

\subsection{A concrete predictor for values and passive derivatives}

Let $Z_{\mathrm{code}}:=[-1,1]^{d_\zeta}$ ($d_\zeta\in\N$) denote an
abstract compact condition-code domain. A scalar spline is a
\emph{neural RQS} when its raw coefficients are supplied by a neural
predictor $H_\Theta:I\times Z_{\mathrm{code}}\to\R^{3K+1}$:
\begin{equation}\label{eq:neural-rqs}
 \widehat{\mathcal{S}}_\Theta(u;v,\zeta)
 =\mathscr{R}\bigl(u;H_\Theta(v,\zeta)\bigr).
\end{equation}
Crucially, the active coordinate $u$ enters only through $\mathscr{R}$,
while $(v,\zeta)$ enter through $H_\Theta$. A neural RQS map on
$\Omega$ is a finite alternating composition of couplings whose scalar
splines have the form \cref{eq:neural-rqs}. For universal realization, our
canonical predictor is the finite-width $\tanh$ ridge network
\begin{equation}\label{eq:ridge-predictor}
 H_\Theta(v,\zeta)
 =\mathbf{b}_0+\sum_{m=1}^{W}\mathbf{a}_m\,
  \tanh\bigl(\alpha_m v+\boldsymbol{\beta}_m^\top\zeta+\gamma_m\bigr),
\end{equation}
with parameters $\Theta=(\mathbf{b}_0,\{\mathbf{a}_m,\alpha_m,\boldsymbol{\beta}_m,\gamma_m\}_{m=1}^W)$
(where $W$ may grow with the requested accuracy, while $\Theta$ is fixed
once accuracy is fixed). Because $\int_{\R}\abs{\tanh'(t)}\,dt=2<\infty$,
the $C^1$ universal approximation theorem~\cite[Corollary~3.4]{hornik1990derivatives}
applies directly.

\begin{lemma}[Simultaneous conditional coefficient approximation]
\label{lem:predictor}
Let $Z_{\mathrm{code}}=[-1,1]^{d_\zeta}$ and suppose
$\mathbf{r},\partial_v\mathbf{r}\in C(I\times Z_{\mathrm{code}};\R^{d_{\mathrm{out}}})$.
For every $\varepsilon>0$, there exist $W\in\N$ and parameters $\Theta$ of
\cref{eq:ridge-predictor} such that
\begin{equation}\label{eq:predictor-errors}
 \sup_{(v,\zeta)\in I\times Z_{\mathrm{code}}}
 \norm{H_\Theta(v,\zeta)-\mathbf{r}(v,\zeta)}_\infty<\varepsilon,
 \qquad
 \sup_{(v,\zeta)\in I\times Z_{\mathrm{code}}}
 \norm{\partial_vH_\Theta(v,\zeta)-\partial_v\mathbf{r}(v,\zeta)}_\infty<\varepsilon.
\end{equation}
If $\mathbf{r}\in C^1(I\times Z_{\mathrm{code}};\R^{d_{\mathrm{out}}})$,
all first derivatives ($\mathbf{r},\partial_v\mathbf{r},D_\zeta\mathbf{r}$)
are approximated simultaneously. Both conclusions extend to any fixed
number of $\tanh$ hidden layers, with widths chosen according to $\varepsilon$.
\end{lemma}
\begin{proof}
If $\mathbf{r}\in C^1(I\times Z_{\mathrm{code}})$, extending to $\R^{1+d_\zeta}$
with compact support and applying \cite[Corollary~3.4]{hornik1990derivatives}
componentwise yields simultaneous $C^1$ approximation. Under the weaker
assumption requiring continuity only in $(v,\zeta)$ for $\mathbf{r}$ and
$\partial_v\mathbf{r}$, extending affinely in $v$, clamping $\zeta$ onto
$Z_{\mathrm{code}}$, convolving with a smooth mollifier to preserve
$\partial_v(\mathbf{r}*\Phi_\delta)=(\partial_v\mathbf{r})*\Phi_\delta$,
and applying the $C^1$ theorem componentwise proves \cref{eq:predictor-errors}
without assuming differentiability in $\zeta$ (\cref{supp:tanh}). Extra
$\tanh$ layers approximate the identity $\tanh(\eta z)/\eta\to z$ in $C^1$
on compact sets as $\eta\downarrow0^+$, transmitting the approximation to
any fixed hidden depth.
\end{proof}

\begin{corollary}[Neural approximation of a spline composition]\label{cor:neural}
Let $G=C_L\circ\cdots\circ C_1$ be a fixed finite composition of alternating
RQS couplings with $K$ bins per layer whose $C^1(I)$ widths, heights, and
slopes satisfy the strict bounds of \cref{prop:inverse-logits}. For every
$\varepsilon>0$, there exist finite $\tanh$ coefficient predictors (of any
fixed positive hidden depth) whose neural RQS composition $\widehat{G}_\Theta$,
with the same $L$ and $K$, satisfies $\conenorm{\widehat{G}_\Theta-G}<\varepsilon$.
\end{corollary}
\begin{proof}
\Cref{prop:inverse-logits} provides bounded $C^1(I)$ target logits $\mathbf{r}_j$,
and \cref{lem:predictor} (without $\zeta$) approximates $\mathbf{r}_j$ and
$\mathbf{r}_j'$ simultaneously on a common bounded box. \Cref{prop:logit}
gives $\conenorm{\widehat{C}_{j,\Theta}-C_j}\to0$ via the $\sqrt{2}$
triangular bound, and \cref{lem:composition} (using uniform continuity of
$DC_j$ on compact $\Omega$) transfers layerwise $C^1$ convergence to
$\conenorm{\widehat{G}_\Theta-G}<\varepsilon$.
\end{proof}

\subsection{One predictor for an entire conditional map family}

To parameterize a family of transformations simultaneously, partition one
shared network's output into $L$ blocks of size $3K+1$:
\begin{equation}\label{eq:layer-output-blocks}
 H_\Theta(v,\zeta)=
 \bigl(H_{\Theta,1}(v,\zeta),\ldots,H_{\Theta,L}(v,\zeta)\bigr)
 \in\R^{L(3K+1)},
\end{equation}
where layer $j\in\{1,\dots,L\}$ reads block $H_{\Theta,j}$ at that layer's
passive coordinate. These are shared-network outputs rather than separate
networks fitted per condition.

\begin{theorem}[Uniform conditional neural realization]\label{cor:conditional}
Let $L,K\in\N$, $Z_{\mathrm{code}}=[-1,1]^{d_\zeta}$, and fix admissible
bounds \cref{eq:decoder-bounds}. For $j=1,\dots,L$, let
$\mathbf{c}_j=(\mathbf{w}_j,\mathbf{h}_j,\mathbf{d}_j)$ satisfy
$\mathbf{c}_j,\partial_v\mathbf{c}_j\in C(I\times Z_{\mathrm{code}};\R^{3K+1})$
and, for all $(v,\zeta)\in I\times Z_{\mathrm{code}}$,
\[
 \sum_{i=0}^{K-1}w_{j,i}=\sum_{i=0}^{K-1}h_{j,i}=1,\qquad
 \begin{cases}
  w_{j,i}>\epsilon_w,\quad h_{j,i}>\epsilon_h,&0\le i<K,\\
  d_{\min}<d_{j,i}<d_{\max},&0\le i\le K.
 \end{cases}
\]
Let $\mathbf{r}_j$ be their inverse logits from \cref{eq:inverse-logits},
and set
\[
 C_{j,\zeta}(x_1,x_2)=
 \begin{cases}
  \bigl(\mathscr{R}(x_1;\mathbf{r}_j(x_2,\zeta)),\,x_2\bigr),&j\text{ odd},\\
  \bigl(x_1,\,\mathscr{R}(x_2;\mathbf{r}_j(x_1,\zeta))\bigr),&j\text{ even},
 \end{cases}
 \qquad
 G_\zeta=C_{L,\zeta}\circ\cdots\circ C_{1,\zeta}.
\]
Then for every $\varepsilon>0$, there exist $W\in\N$ and parameters $\Theta$
of a width-$W$ $\tanh$ predictor $H_\Theta:I\times Z_{\mathrm{code}}\to\R^{L(3K+1)}$
of the form \cref{eq:ridge-predictor,eq:layer-output-blocks} such that
\begin{equation}\label{eq:conditional-map}
 \sup_{\zeta\in Z_{\mathrm{code}}}
 \conenorm{\widehat{G}_{\Theta,\zeta}-G_\zeta}<\varepsilon,
\end{equation}
where $\widehat{G}_{\Theta,\zeta}=\widehat{C}_{L,\Theta,\zeta}\circ\cdots\circ\widehat{C}_{1,\Theta,\zeta}$
replaces $\mathbf{r}_j$ with $H_{\Theta,j}$, and $\Theta$ is independent
of $\zeta$.
\end{theorem}
\begin{proof}
By \cref{prop:inverse-logits} (using compactness of $I\times Z_{\mathrm{code}}$),
the stacked vector $\mathbf{r}=(\mathbf{r}_1,\dots,\mathbf{r}_L)$ and
$\partial_v\mathbf{r}$ are continuous and uniformly bounded on
$I\times Z_{\mathrm{code}}$. \Cref{lem:predictor} supplies finite $\tanh$
predictors $H_n$ satisfying $\sup_{I\times Z_{\mathrm{code}}}(\norm{H_n-\mathbf{r}}_\infty+\norm{\partial_vH_n-\partial_v\mathbf{r}}_\infty)\to0$;
for large $n$, all $H_n$ and $\mathbf{r}$ share one box $[-B,B]^{3K+1}$,
so \cref{prop:logit} and the $\sqrt{2}$ triangular bound give
\[
 \eta_n:=\max_{1\le j\le L}\sup_{\zeta\in Z_{\mathrm{code}}}
 \conenorm{\widehat{C}_{j,n,\zeta}-C_{j,\zeta}}\longrightarrow0.
\]
Moreover, by \cref{lem:decoder} and continuity of $\mathbf{r}_j,\partial_v\mathbf{r}_j$
on the compact product $I\times Z_{\mathrm{code}}$, the layer Jacobians
$(\mathbf{x},\zeta)\mapsto DC_{j,\zeta}(\mathbf{x})$ are uniformly bounded
by $M_{\mathrm{jac}}<\infty$ and share a common spatial modulus of continuity
$\omega_C(t)\to0$ ($t\downarrow0^+$) across all $j$ and $\zeta\in Z_{\mathrm{code}}$.
Applying \cref{lem:composition} (modulus-of-continuity form) at each fixed
$\zeta$ with $e_0=e_1=\eta_n$ and choosing $n$ sufficiently large yields
\cref{eq:conditional-map} uniformly over $\zeta\in Z_{\mathrm{code}}$ with
$\Theta$ independent of $\zeta$.
\end{proof}

If a conditional target family $\{F_\zeta\}_{\zeta\in Z_{\mathrm{code}}}$
admits feasible spline coefficients as in \cref{cor:conditional} with
uniform spline error $\sup_{\zeta}\conenorm{G_\zeta-F_\zeta}\le\varepsilon_{\mathrm{spline}}$,
then \cref{cor:conditional} yields one shared neural predictor achieving
\begin{equation}\label{eq:conditional-budget}
 \sup_{\zeta\in Z_{\mathrm{code}}}
 \conenorm{\widehat{G}_{\Theta,\zeta}-F_\zeta}
 \leq \varepsilon_{\mathrm{spline}}+\varepsilon_{\mathrm{predictor}}
\end{equation}
(note that for a given feasible spline composition at fixed $L$ and $K$,
this makes the predictor error $\varepsilon_{\mathrm{predictor}}$ arbitrarily
small while retaining the fixed spline error $\varepsilon_{\mathrm{spline}}$).
\Cref{supp:neural} in the Supplementary Material extends this realization directly to the
three-hidden-layer coordinate network~\cref{eq:instance-coordinate-network}
and the shared-modulation FiLM predictor~\cref{eq:film} under a fixed linear
code readout $\mathbf{A}_c T_j(v;\mathbf{c})=\zeta$.

\begin{remark}[Instance optimization versus data-driven models]
\label{rem:instance-vs-datadriven}
\Cref{cor:neural,cor:conditional} characterize the two registration regimes:
in \emph{instance optimization}, weights $\Theta$ fit a single
transformation $G:\Omega\to\Omega$, so the predictor depends only on $v\in I$
(\cref{cor:neural}); in \emph{data-driven models},
a single trained parameter set $\Theta$ predicts transformations across an
entire condition population $\zeta\in Z_{\mathrm{code}}$ without test-time
re-optimization, requiring simultaneous dependence on $(v,\zeta)$ as
established uniformly by \cref{cor:conditional}.
\end{remark}

%% file: sections/movable_bins.tex
\section{Resolution Efficiency of Movable Bins}\label{sec:adaptive}

Based on the preceding sections, input-knot partitions for a scalar RQS layer
with at most $K$ bins fall into three nested families: uniform static knots
($\mathcal{U}_K$), general static knots ($\mathcal{F}_K$, fixed across $v$
but freely placed for a given target), and moving knots ($\mathcal{M}_K$,
varying smoothly with $v$), satisfying $\mathcal{U}_K\subseteq\mathcal{F}_K\subseteq\mathcal{M}_K$
(with equality when $K=1$). By itself, this inclusion does not quantify the
\emph{bin budget}---the smallest integer $K$ needed to approximate every
target in a class within joint $C^1$ error $\varepsilon$. We establish a sharp
budget separation for a class of localized moving deformations: at any fixed
modulation amplitude $\lambda\in(0,\lambda_0]$ and sufficiently small joint
tolerance $0<\varepsilon<\lambda c_*$, as the deformation band of width $2\ell$
narrows ($\ell\downarrow0$), moving knots attain tolerance $\varepsilon$ with
an $O(1)$ bin budget independent of $\ell$, whereas both static families
require $\Theta(\ell^{-1})$ bins.

\subsection{A moving local structure}

Let $\mathcal{P}$ be a nonempty class of smooth, compactly supported
templates satisfying
\begin{equation}\label{eq:profile-class}
 \varphi\in C^5(\R),\qquad
 \operatorname{supp}\varphi\subset[-1,1],\qquad
 \norm{\varphi}_\infty\geq b>0,\qquad
 \norm{\varphi^{(j)}}_\infty\leq B_j\quad(0\leq j\leq5).
\end{equation}
For the center-path parameters $\eta\in(0,\tfrac12)$, $V>0$, and $d>0$,
assume the nonemptiness condition $0<d\le\min\{V,1-2\eta\}$ (witnessed
by $\mu(v)=\eta+dv$), and let $\mathcal{C}(\eta,V,d)$ be the class of
paths $\mu\in C^1(I)$ obeying
\begin{equation}\label{eq:center-class}
 \eta\leq\mu(v)\leq1-\eta,\qquad
 \norm{\mu'}_\infty\leq V,\qquad
 \max_I\mu-\min_I\mu\geq d>0.
\end{equation}
For each $\varphi\in\mathcal{P}$ and $\mu\in\mathcal{C}(\eta,V,d)$, define
the transported narrow-band target $f_{\ell,\lambda}:\Omega\to I$ by
\begin{equation}\label{eq:transported-profile}
 f_{\ell,\lambda}(u,v)
   =u+\lambda\ell\,
       \varphi\!\left(\frac{u-\mu(v)}{\ell}\right),
 \quad 0<\ell<\eta/2,\quad 0<\lambda\leq\lambda_0,
\end{equation}
where $\lambda_0B_1<1$. Because $\mu(v)\pm\ell\in(\eta/2,1-\eta/2)\subset(0,1)$
and $\varphi(\pm1)=0$, $f_{\ell,\lambda}$ satisfies global scalar
admissibility \cref{eq:scalar-admissibility} with $m=1-\lambda_0B_1\le (f_{\ell,\lambda})_u\le 1+\lambda_0B_1$.
For each $v\in I$, the perturbation $f_{\ell,\lambda}(u,v)-u$ is supported
inside $[\mu(v)-\ell,\mu(v)+\ell]$ of width $2\ell$; as $v$ varies over
$I$, the center $\mu(v)$ sweeps an interval of length at least $d$
(e.g., an affine path creates a diagonal band across $\Omega$).
Crucially, $(f_{\ell,\lambda})_u-1=\lambda\varphi'((u-\mu(v))/\ell)$,
so shrinking the band width $2\ell$ leaves the active-derivative
perturbation amplitude proportional to $\lambda$.

For any integer $K\ge1$, we compare three scalar RQS families on $\Omega$
with $K'\in\{1,\dots,K\}$ bins, where the output knots
$0=b_0(v)<\cdots<b_{K'}(v)=1$ and positive knot slopes $d_i(v)>0$
($0\le i\le K'$) vary freely in $C^1(I)$ without restriction to exact target
values or derivatives:
\begin{itemize}
 \item $\mathcal{U}_K$: uniform static input knots $a_i=i/K'$;
 \item $\mathcal{F}_K$: arbitrary static $v$-independent input knots
 $0=a_0<a_1<\cdots<a_{K'}=1$, allowed to be chosen for each target
 $f_{\ell,\lambda}$ individually;
 \item $\mathcal{M}_K$: moving $C^1(I)$ input knots $0=a_0(v)<a_1(v)<\cdots<a_{K'}(v)=1$.
\end{itemize}
Writing $\mathcal{T}_{\ell,\lambda}$ for the target family
\cref{eq:profile-class,eq:center-class,eq:transported-profile} at parameters
$(\ell,\lambda)$, the minimax bin budget of a family $\mathcal{X}_K\in\{\mathcal{U}_K,\mathcal{F}_K,\mathcal{M}_K\}$
for accuracy $\varepsilon>0$ is
\[
 K_X(\varepsilon;\ell)
 :=\inf\Bigl\{K\ge1:\sup_{f\in\mathcal{T}_{\ell,\lambda}}\inf_{S\in\mathcal{X}_K}\jointnorm{S-f}\le\varepsilon\Bigr\}.
\]

\Needspace{4\baselineskip}
\begin{theorem}[Resolution efficiency of moving input knots]
\label{thm:resolution-efficiency}
Fix $b,B_0,\ldots,B_5$, $\eta\in(0,\tfrac12)$, $V>0$, $0<d\le\min\{V,1-2\eta\}$,
and $\lambda_0$ with $m=1-\lambda_0B_1>0$. For the nonempty target class
\cref{eq:profile-class,eq:center-class,eq:transported-profile}, there exist
constants $C_0,C_1,C_U,c_*>0$ depending only on these fixed parameters
(independent of $\ell$, $\lambda\in(0,\lambda_0]$, $n,K$, $\varphi$, and
$\mu$) such that uniformly over $\mathcal{T}_{\ell,\lambda}$:
\begin{enumerate}
\item With $n$ uniform moving bins across $[\mu(v)-\ell,\mu(v)+\ell]$
and two exterior identity bins, a spline $S\in\mathcal{M}_{n+2}$ satisfies
\begin{align}
 \supnorm{S-f}&\leq C_0\lambda\ell n^{-4},\qquad
 \supnorm{S_u-f_u}\leq C_1\lambda n^{-3},
 \label{eq:resolution-moving}\\
 S_v-f_v&=-\mu'(v)(S_u-f_u).
 \label{eq:resolution-passive}
\end{align}
Hence $\supnorm{S_v-f_v}\leq V\supnorm{S_u-f_u}$ and
$\jointnorm{S-f}\leq C\lambda(1+V)n^{-3}$ with $C$ depending only on the
same fixed bounds.
\item Fix $K\geq1$. Whenever $4\ell(K-1)<d$, every static representation
has a uniform active-derivative lower bound
\begin{equation}\label{eq:resolution-static}
 \inf_{S\in\mathcal{F}_K}\supnorm{S_u-f_u}
       \geq\lambda c_*,
\end{equation}
where the infimum optimizes static input knots, $C^1(I)$ output knots,
and $C^1(I)$ positive slopes jointly over all of $\Omega$; the same bound
holds for the subclass $\mathcal{U}_K$.
\item Whenever $K\ell\geq1$, the uniform-bin interpolant satisfies
\begin{equation}\label{eq:resolution-uniform}
 \jointnorm{S-f}\leq C_U\lambda(1+V)(K\ell)^{-3}.
\end{equation}
\end{enumerate}
Consequently, at fixed $\lambda\in(0,\lambda_0]$ and small joint
first-order tolerance $0<\varepsilon<\lambda c_*$, the worst-target bin
budgets obey
\begin{equation}\label{eq:resolution-budgets}
 K_F(\varepsilon;\ell)=\Theta(\ell^{-1}),\qquad
 K_U(\varepsilon;\ell)=\Theta(\ell^{-1}),\qquad
 K_M(\varepsilon;\ell)
 \leq 2+C\left(\frac{\lambda(1+V)}{\varepsilon}\right)^{1/3}.
\end{equation}
\end{theorem}

\begin{proof}[Proof idea]
In the band coordinate $t=(u-\mu(v))/\ell\in[-1,1]$, the moving-bin
interpolant tracks the fixed reference profile $g(t):=t+\lambda\varphi(t)$
for every $v$ while remaining identically $u$ on the two exterior flanks;
since $g$ differs from $t$ by order $\lambda$, the $C^5$ bounds of
\cref{supp:fixed} scale linearly in $\lambda$ (via $\lambda^2\le\lambda_0\lambda$),
yielding \cref{eq:resolution-moving}, and the translated shape identity
$S(u;v)-u=\ell\bigl(\mathcal{S}_{\mathrm{ref}}((u-\mu(v))/\ell)-(u-\mu(v))/\ell\bigr)$
differentiates directly to \cref{eq:resolution-passive}. For static partitions with $4\ell(K-1)<d$,
some slice $v_*\in I$ places the active band $[\mu(v_*)-\ell,\mu(v_*)+\ell]$
plus symmetric exterior flanks $[\mu(v_*)-2\ell,\mu(v_*)-\ell]$ and
$[\mu(v_*)+\ell,\mu(v_*)+2\ell]$ strictly inside a single fixed bin
$[a_{i_*},a_{i_*+1}]$. On that bin, subtracting the affine baseline $u+(S(u_-;v_*)-u_-)$ (with
$u_-:=\mu(v_*)-2\ell$) from $S(u;v_*)$ produces a rational function in $t$
of degree at most $(3,2)$ (cubic numerator from the quadratic RQS numerator
minus an affine multiple of the quadratic denominator $D_{\rat}>0$). Because
$f(u_-,v_*)-u_-=0$, integrating $S_u-f_u$ from $u_-$ over $[\mu(v_*)-2\ell,\mu(v_*)+2\ell]$
(length $4\ell$) bounds this $(3,2)$ rational approximation error to
$\lambda\ell\varphi$ by $4\ell\supnorm{S_u-f_u}$, which for
$\supnorm{S_u-f_u}<\lambda c_*$ contradicts a uniform degree-$(3,2)$
rational-extrapolation obstruction on $[-2,2]$. Finally, rescaling $w=1/K$ in the band
yields \cref{eq:resolution-uniform} whenever $K\ell\ge1$. Complete proofs
are given in \cref{supp:resolution}.
\end{proof}

To interpret the resource separation, fix $\lambda\in(0,\lambda_0]$ and
a small tolerance $0<\varepsilon<\lambda c_*$. Movable bins satisfy this
tolerance with $n=O((\lambda(1+V)/\varepsilon)^{1/3})$ independent of
$\ell$. By contrast, \cref{eq:resolution-static} forces any static
approximation attaining error $<\lambda c_*$ to satisfy $K\geq1+d/(4\ell)$.
Narrowing the moving band forces static budgets to grow like $\ell^{-1}$
because static walls must blanket the entire sweep of $\mu(I)$, whereas
movable bins translate fine resolution with $\mu(v)$ at $O(1)$ budget.
This comparison concerns one scalar layer; the numerical experiments below
also examine additional layers.

\subsection{A numerical example}
\label{sec:synthetic-fitting}

We use the target family of \cref{eq:transported-profile} directly:
\begin{equation}\label{eq:single-band-target}
 f(u,v)=u+\lambda\ell\,
   \varphi\!\left(\frac{u-0.25-0.5v}{\ell}\right),
 \qquad
 \varphi(t)=
 \begin{cases}
  (1-t^2)^6,& |t|<1,\\
  0,& |t|\geq1.
 \end{cases}
\end{equation}
We fix $\lambda=0.8/\norm{\varphi'}_\infty\approx0.3561$ and vary
$\ell\in\{0.12,0.06,0.03,0.015\}$. Every target satisfies
$0.2\leq f_u\leq1.8$ and fixes the active endpoints.
The associated square map is $(u,v)\mapsto(f(u,v),v)$.
We compare the three input-partition strategies with
$K\in\{8,16,32\}$ bins.

We optimize the spline coefficients directly, without a neural
predictor. At each of 33 equally spaced passive positions, output
knots and slopes are free in all three methods. Fixed bins use a
uniform input partition; optimized static bins learn one input
partition shared by all passive positions; movable bins learn an input
partition at each position. At every sampled point $(u,v)$, we
penalize both the function error and the active-derivative error:
\begin{equation}\label{eq:synthetic-objective}
 \mathcal L(u,v;S)=
 \left(\frac{S(u,v)-f(u,v)}{\lambda\ell}\right)^2
 +\left(\frac{S_u(u,v)-f_u(u,v)}{\lambda}\right)^2.
\end{equation}
The fitting objective $J$ is a weighted average of this pointwise
loss over the sampled points. The two terms are normalized by the
displacement and derivative scales of the target. Each fit uses
3,000 Adam steps and up to 500 L-BFGS iterations.

We evaluate on a separate dense set of active-coordinate samples
at the same 33 passive positions. We report the maximum sampled
function error $E_0$ and analytic active-derivative error $E_u$.

\input{experiments_synthetic_20261103/single_band/bin_table}

Movable bins attain lower value and active-derivative errors than
both alternatives for every tested width and bin count.
Compared with optimized static bins, movable bins reduce the maximum
function error by a median factor of 176.8 and the maximum
active-derivative error by a median factor of 33.0 across these
comparisons. \Cref{tab:synthetic-bins} shows that increasing the bin
count improves all three methods, while movable bins maintain the
lowest errors.

\begin{figure}[htb]
 \centering
 \includegraphics[width=\linewidth]{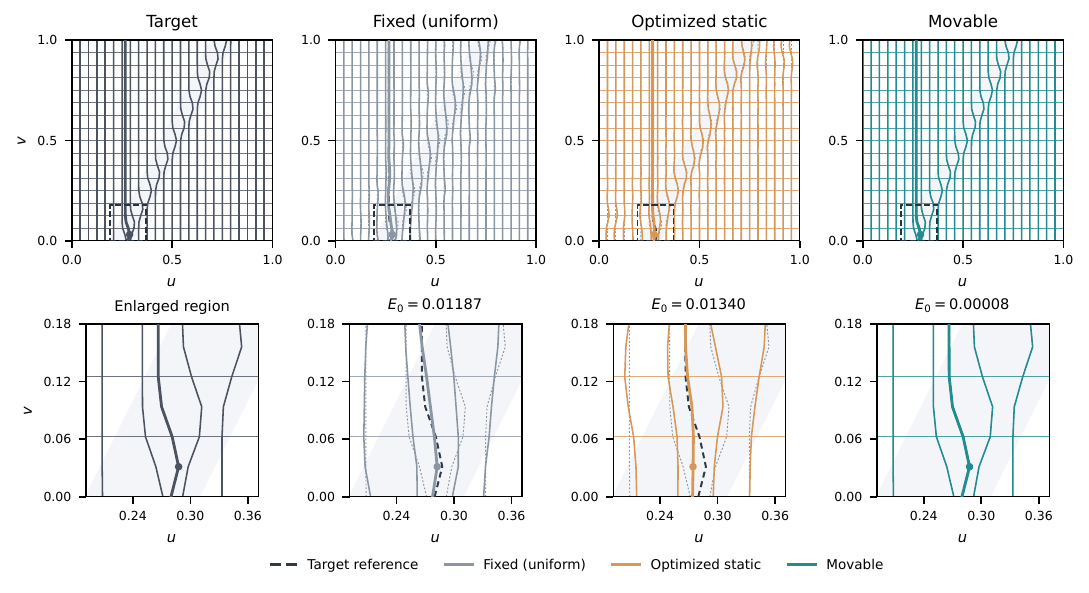}
 \caption{Deformation grids for eight bins and $\ell=0.06$.
 Columns show the target, uniform fixed bins, optimized static bins,
 and movable bins. The lower row enlarges the same boxed region
 in each column. Bold curves trace the same input coordinate line;
 dots mark corresponding points. Dashed curves show the target
 reference.}
 \label{fig:synthetic-grids}
\end{figure}

\begin{figure}[htb]
 \centering
 \includegraphics[width=\linewidth]{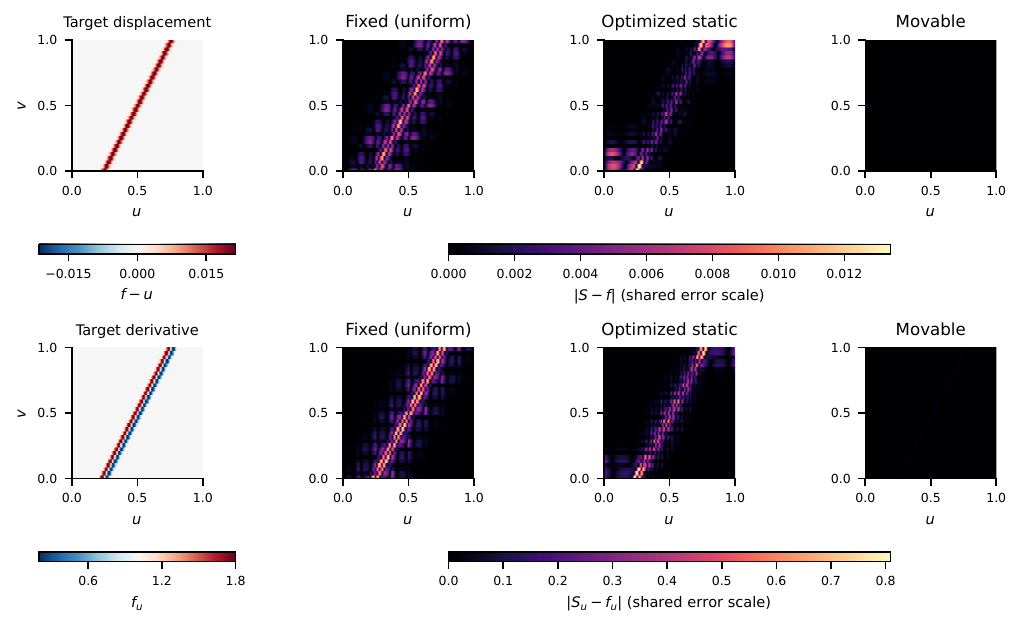}
 \caption{Value and active-derivative errors for the eight-bin example
 in \cref{fig:synthetic-grids}. The first column shows the target
 displacement $f-u$ and derivative $f_u$; the other columns show
 absolute fitting errors. Each error row uses one shared color scale
 across the three methods.}
 \label{fig:synthetic-errors}
\end{figure}

\Cref{fig:synthetic-grids,fig:synthetic-errors} show $K=8$ and
$\ell=0.06$.
The optimized static fit has $E_0=1.3402\times10^{-2}$ and
$E_u=0.8092$, whereas the movable fit has
$E_0=7.6871\times10^{-5}$ and $E_u=0.03943$:
reductions of 174.3-fold and 20.5-fold, respectively.
The enlarged grids show that movable bins closely follow the local
bending of the target coordinate lines, whereas both static
partitions leave visible position errors. The heatmaps show the same
advantage in both function values and active derivatives, with the
remaining errors concentrated around the moving deformation.

We also compose one, two, or three independently parameterized scalar
layers with eight bins per layer, using the same four target widths.
For this depth comparison, each configuration receives 3,000 Adam
steps and up to 500 L-BFGS iterations of joint coefficient
optimization.

\input{experiments_synthetic_20261103/single_band/depth_table}

\Cref{tab:synthetic-depth} shows that the median fitting objective
decreases with depth for all three methods. Additional layers
improve the accuracy of both static partitions, but movable bins
retain the lowest median function and active-derivative errors at
every tested depth. Their lowest median errors are attained with
two layers.

%% file: experiments_synthetic_20261103/single_band/bin_table.tex
% Generated from single-band coefficients; no multiband results.
\begin{table}[htb]
\centering\small
\caption{Approximation errors for different bin counts. Entries are medians over the four tested widths. Lower is better.}\label{tab:synthetic-bins}
\setlength{\tabcolsep}{5pt}
\begin{tabular}{rlrrr}
\hline
$K$ & Input bins & $E_0$ & $E_u$ & $J$ \\
\hline
8 & Fixed (uniform) & $8.61\!\times\!10^{-3}$ & $0.773$ & $4.65\!\times\!10^{-1}$ \\
 & Optimized static & $7.60\!\times\!10^{-3}$ & $0.806$ & $3.29\!\times\!10^{-1}$ \\
 & Movable & $\boldsymbol{6.25\!\times\!10^{-5}}$ & $\boldsymbol{0.039}$ & $\boldsymbol{2.20\!\times\!10^{-4}}$ \\
\hline
16 & Fixed (uniform) & $4.13\!\times\!10^{-3}$ & $0.616$ & $2.45\!\times\!10^{-1}$ \\
 & Optimized static & $3.09\!\times\!10^{-3}$ & $0.503$ & $9.33\!\times\!10^{-2}$ \\
 & Movable & $\boldsymbol{8.60\!\times\!10^{-6}}$ & $\boldsymbol{0.009}$ & $\boldsymbol{5.82\!\times\!10^{-6}}$ \\
\hline
32 & Fixed (uniform) & $1.40\!\times\!10^{-3}$ & $0.306$ & $8.28\!\times\!10^{-2}$ \\
 & Optimized static & $4.20\!\times\!10^{-4}$ & $0.140$ & $4.47\!\times\!10^{-3}$ \\
 & Movable & $\boldsymbol{8.94\!\times\!10^{-7}}$ & $\boldsymbol{0.001}$ & $\boldsymbol{8.27\!\times\!10^{-8}}$ \\
\hline
\end{tabular}
\end{table}

%% file: experiments_synthetic_20261103/single_band/depth_table.tex
% Generated from single-band coefficients; no multiband results.
\begin{table}[htb]
\centering\small
\caption{Approximation errors for compositions of $L$ scalar layers, with $K=8$ bins per layer. Entries are medians over the four tested widths; $LK$ is the total bin count. Lower is better.}\label{tab:synthetic-depth}
\setlength{\tabcolsep}{5pt}
\begin{tabular}{rrrlrrr}
\hline
$L$ & $K$ & $LK$ & Input bins & $E_0$ & $E_u$ & $J$ \\
\hline
1 & 8 & 8 & Fixed (uniform) & $8.61\!\times\!10^{-3}$ & $0.773$ & $4.65\!\times\!10^{-1}$ \\
 & & & Optimized static & $7.61\!\times\!10^{-3}$ & $0.806$ & $3.26\!\times\!10^{-1}$ \\
 & & & Movable & $\boldsymbol{6.51\!\times\!10^{-5}}$ & $\boldsymbol{0.043}$ & $\boldsymbol{1.77\!\times\!10^{-4}}$ \\
\hline
2 & 8 & 16 & Fixed (uniform) & $6.20\!\times\!10^{-3}$ & $0.669$ & $2.23\!\times\!10^{-1}$ \\
 & & & Optimized static & $6.23\!\times\!10^{-3}$ & $0.619$ & $7.90\!\times\!10^{-2}$ \\
 & & & Movable & $\boldsymbol{4.56\!\times\!10^{-5}}$ & $\boldsymbol{0.026}$ & $\boldsymbol{3.18\!\times\!10^{-5}}$ \\
\hline
3 & 8 & 24 & Fixed (uniform) & $4.33\!\times\!10^{-3}$ & $0.670$ & $9.91\!\times\!10^{-2}$ \\
 & & & Optimized static & $3.38\!\times\!10^{-3}$ & $0.496$ & $1.56\!\times\!10^{-2}$ \\
 & & & Movable & $\boldsymbol{5.55\!\times\!10^{-5}}$ & $\boldsymbol{0.032}$ & $\boldsymbol{2.59\!\times\!10^{-5}}$ \\
\hline
\end{tabular}
\end{table}

%% file: methods_pairrqs_20261101/pairrqs_methods.tex
% Standalone, integration-ready method section; no legacy inner updates.
\providecommand{\PairRQSMethodPath}{methods_pairrqs_20261101}
\providecommand{\PairRQSFigurePath}{\PairRQSMethodPath/diagrams/compact_reference/figures}
\providecommand{\PairRQSSplineReference}{pairarchdurkan2019}
% The accepted compact figures are the default. Preserve text-only and the
% historical A/B preview switches without changing their sources.
\providecommand{\PairRQSFinalOnly}[1]{%
 \ifdefined\PairRQSMethodVariant\else
  \ifdefined\PairRQSMethodTextOnly\else #1\fi
 \fi}

\section{hyperRQS: Image-Conditioned Continuous Registration}
\label{sec:architecture}
\label{sec:pairarch-method}
\label{sec:pairarch-couplings}

hyperRQS converts an image pair into a continuous coordinate map.
Let $F,M:\Omega\to\mathbb R$ be the fixed and moving images on
$\Omega=[0,1]^2$. The predicted sampling map
$\Phi:\Omega_F\to\Omega_M$ gives the registered image $M\circ\Phi$.
Image features determine the spline coefficients, and RQS couplings
evaluate the resulting transformation at any spatial coordinate.

Each hyperRQS update has eight
alternating couplings, with eight bins and 25 raw coefficients per
scalar spline, decoded as in \cref{eq:spline-decoder}. The decoder bounds are
$\epsilon_w=\epsilon_h=0.005$, $d_{\min}=0.01$, and $d_{\max}=50$.

At update $k$, the predicted coefficients $\vartheta_{k,i}(p)$ define
\begin{equation}
 C_{k,i}(x,y)=
 \begin{cases}
  \bigl(\mathscr R(x;\vartheta_{k,i}(y)),y\bigr),&i\ \text{odd},\\
  \bigl(x,\mathscr R(y;\vartheta_{k,i}(x))\bigr),&i\ \text{even},
 \end{cases}
 \qquad \delta_k=C_{k,8}\circ\cdots\circ C_{k,1}.
 \label{eq:pairarch-coupling}
\end{equation}
The predictor uses the passive coordinate of each layer's current
input. The active coordinate enters only the scalar spline.
Three updates share the encoder and coefficient-predictor weights;
the current image pair determines the coefficients at each update.

\ifdefined\PairRQSIntegratedArticle\else
\PairRQSFinalOnly{\input{\PairRQSMethodPath/../sections/rqs_illustration}}
\fi

\subsection{Coordinate networks and image-pair conditioning}
\label{sec:pairarch-encoding}
\label{sec:pairarch-conditioner}
\label{sec:conditioning}

For instance-specific optimization, a coordinate-only network
$r_i(p)=H_{\theta_i}(p)$ predicts the raw spline coefficients of
coupling $i$ from its passive coordinate $p$. A positional encoding
first maps the scalar input to
\[
 \psi(p)=\bigl[p,\{\sin(2^j\pi p),\cos(2^j\pi p)\}_{j=1}^{n}\bigr]^\top
 \in\mathbb R^{2n+1}.
\]
Three tanh hidden layers and a linear output then give
\begin{equation}
 \begin{aligned}
 h_{i,1}(p)&=\tanh\bigl(A_{i,1}\psi(p)+b_{i,1}\bigr),\\
 h_{i,j}(p)&=\tanh\bigl(A_{i,j}h_{i,j-1}(p)+b_{i,j}\bigr),
                  \qquad j=2,3,\\
 r_i(p)&=A_{i,4}h_{i,3}(p)+b_{i,4}\in\mathbb R^{3K+1}.
 \end{aligned}
 \label{eq:instance-coordinate-network}
\end{equation}
The weights $\theta_i$ are optimized for each image pair through
the registration loss. The output supplies $K$ raw widths, $K$ raw
heights, and $K+1$ raw knot slopes to the RQS decoder.

hyperRQS instead learns an image-conditioned coefficient predictor
across image pairs. The passive coordinate is positionally encoded
with $n=4$ and mapped through a width-64 tanh layer. Three subsequent
hidden layers combine this coordinate representation with encoded
image features through feature-wise modulation; a linear readout
produces $r_i(p;c)$ (Figure~\ref{fig:pairarch-conditioner}).

At update $k$, a shared encoder processes $F$ and the current
registered moving image $W_{k-1}$, with $W_0=M$.
For a $128\times128$ input,
three residual blocks with stride two produce
$U_1\in\mathbb R^{24\times64\times64}$,
$U_2\in\mathbb R^{48\times32\times32}$, and
$U_3\in\mathbb R^{128\times16\times16}$.
Each block has a residual branch of two group-normalized $3\times3$
convolutions and a parallel $1\times1$ projection shortcut~\cite{pairarchhe2016}.
GELU follows the first convolution and the addition of the two
branches (Figure~\ref{fig:pairarch-resblock}).

\PairRQSFinalOnly{%
\begin{figure}[htb]
 \centering
 \includegraphics[width=\linewidth,keepaspectratio]{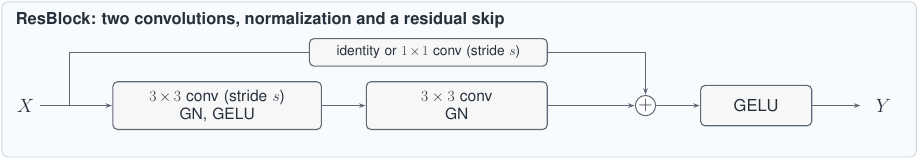}
 \caption{\textbf{Residual feature block.} Two normalized convolutions are
 combined with an identity or projected skip. The first convolution and
 skip use stride two in the encoder; same-resolution refinement uses stride
 one. GELU follows the first normalization and the residual sum.}
 \label{fig:pairarch-resblock}
\end{figure}
}

\PairRQSFinalOnly{%
\begin{figure}[htb]
 \centering
 \includegraphics[width=\linewidth,keepaspectratio]{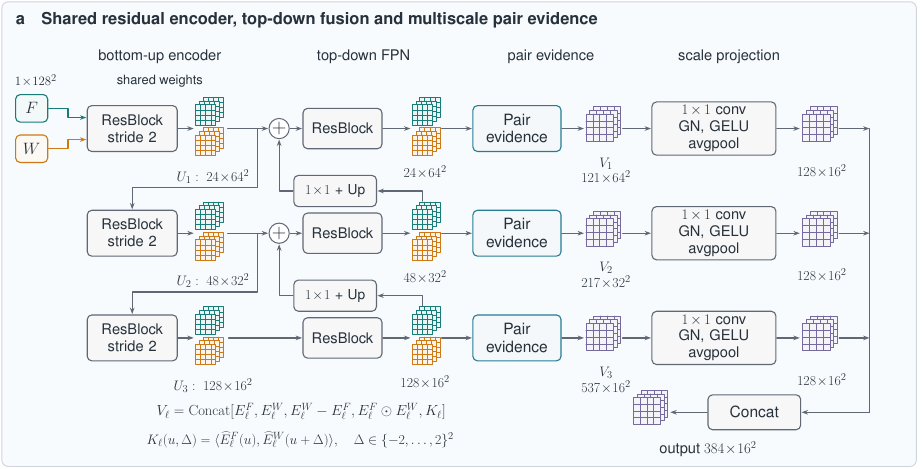}
 \caption{\textbf{Multiscale pair evidence.} A weight-shared encoder processes
 the two images independently. Top-down features combine with lateral
 encoder features. Ordered appearance and local correlation yield one
 evidence tensor per scale; projection, pooling and concatenation produce
 the common-resolution input to lattice fusion. Dimensions are attached
 to tensors.}
 \label{fig:pairarch-pyramid}
\end{figure}
}

A top-down feature pyramid combines coarse and fine image
information~\cite{pairarchlin2017}:
\begin{equation}
 \begin{split}
 E_3&=R'_3(U_3),\\
 E_2&=R'_2\bigl(U_2+\operatorname{Up}(P_{128\to48}E_3)\bigr),\\
 E_1&=R'_1\bigl(U_1+\operatorname{Up}(P_{48\to24}E_2)\bigr).
 \end{split}
 \label{eq:pairarch-fpn}
\end{equation}
Here $P$ is a $1\times1$ convolution, $\operatorname{Up}$ is bilinear
upsampling to the next finer grid, and $R'_\ell$ is a stride-one
residual block. The three outputs retain the sizes of $U_1,U_2,U_3$.

At each scale, a local correlation volume encodes candidate
correspondences between the fixed and moving features, following
cost-volume matching~\cite{pairarchsun2018}:
\begin{equation}
 K_\ell(u,\Delta)
 =\left\langle\widehat E^F_\ell(u),
                   \widehat E^W_\ell(u+\Delta)\right\rangle,
 \qquad \Delta\in\{-2,-1,0,1,2\}^2.
 \label{eq:pairarch-correlation}
\end{equation}
Here $u$ is a two-dimensional feature position, and the hats denote
normalization across channels. The 25 offsets form 25 correlation
channels; offsets are measured on the feature grid, with replicate
padding at its boundary. These channels are combined with appearance
features in the fixed order
\begin{equation}
 V_\ell=\operatorname{Concat}
 [E^F_\ell,E^W_\ell,E^W_\ell-E^F_\ell,
  E^F_\ell\odot E^W_\ell,K_\ell].
 \label{eq:pairarch-pair-fusion}
\end{equation}
The resulting evidence tensors have 121, 217, and 537 channels.
Scale-specific projection heads, each comprising a $1\times1$
convolution, group normalization, and GELU, embed them into 128
channels. Adaptive average pooling aligns all three scales on a
$16\times16$ grid. Channel-wise concatenation yields a 384-channel
tensor, which two residual fusion blocks reduce to 256 and then
128 channels. A final $1\times1$ convolution produces the joint
feature map $Z_k\in\mathbb R^{128\times16\times16}$
(Figure~\ref{fig:pairarch-pyramid}).

Write $Z_k[:,a,b]\in\mathbb R^{128}$ for the feature vector at
row $a$ (the $y$ direction) and column $b$ (the $x$ direction),
where $a,b\in\{0,\ldots,15\}$. The two axis-wise means are
\[
 (\operatorname{Mean}_x Z_k)[a]
   =\frac1{16}\sum_{b=0}^{15}Z_k[:,a,b],\qquad
 (\operatorname{Mean}_y Z_k)[b]
   =\frac1{16}\sum_{a=0}^{15}Z_k[:,a,b].
\]
Thus $\operatorname{Mean}_x$ averages over columns and retains the
$y$ position, whereas $\operatorname{Mean}_y$ averages over rows and
retains the $x$ position. Each produces 16 vectors in
$\mathbb R^{128}$, forming a passive-coordinate track. Averaging
over both axes gives the global vector
$g_k=16^{-2}\sum_{a,b=0}^{15}Z_k[:,a,b]\in\mathbb R^{128}$.
A learned channel gate $a_i\in\mathbb R^{128}$ specializes
the appropriate track to coupling $i$:
\begin{equation}
 T_{k,i}=(1+\tanh a_i)\odot
 \begin{cases}
  \operatorname{Mean}_x Z_k,&i\ \text{odd},\\
  \operatorname{Mean}_y Z_k,&i\ \text{even}.
 \end{cases}
 \qquad \mathcal C_k=(g_k,T_{k,1},\ldots,T_{k,8}).
 \label{eq:pairarch-tracks}
\end{equation}
Thus an $x$-active layer reads a track indexed by $y$, and a $y$-active
layer reads one indexed by $x$. The global vector and all eight
tracks are stored as the context $\mathcal C_k$
(Figure~\ref{fig:pairarch-tracks}).

\PairRQSFinalOnly{%
\begin{figure}[htb]
 \centering
 \includegraphics[width=\linewidth,keepaspectratio]{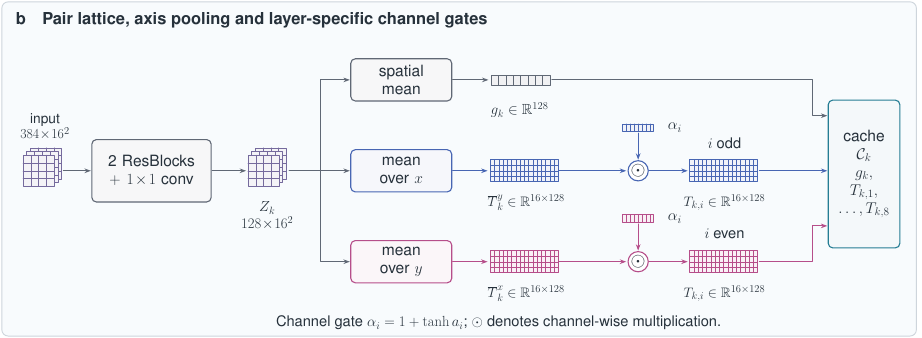}
 \caption{\textbf{Pair lattice and cached tracks.} Residual fusion produces
 $Z_k$. Spatial averaging yields the global vector; averaging along either
 axis yields the corresponding passive-coordinate track. Learned
 channel gates specialize these tracks to the eight coupling layers.
 Circled $\odot$ denotes channel-wise multiplication.}
 \label{fig:pairarch-tracks}
\end{figure}
}

The track vectors are stored at positions $p_j=j/15$,
$j=0,\ldots,15$. For $p\in[p_j,p_{j+1}]$, the local feature is
the weighted average of the two neighboring vectors:
\[
 e_{k,i}(p)=(1-\alpha)T_{k,i}[j]+\alpha T_{k,i}[j+1],
 \qquad \alpha=\frac{p-p_j}{p_{j+1}-p_j}.
\]
The local feature conditions the coordinate network through FiLM
(feature-wise linear modulation)~\cite{pairarchperez2018}.
An affine projection of $e_{k,i}(p)$ predicts channel-wise scales
and shifts. Each of three width-64 FiLM blocks applies these scales
and shifts to its tanh activations. The encoded coordinate enters
through an initial tanh projection.
Writing $c=\mathcal C_k$, $T_i(p;c)=e_{k,i}(p)$, and $g(c)=g_k$,
the coefficient predictor is
\begin{equation}\label{eq:film}
\begin{aligned}
 g_{i,0}&=\tanh\bigl(W_{i,0}\psi(p)+b_{i,0}\bigr),
 &(\gamma_i,\beta_i)&=W_{i,T}T_i(p;c)+b_{i,T},\\
 g_{i,j}&=\tanh(W_{i,j}g_{i,j-1}+b_{i,j})
               \odot(1+\tanh\gamma_i)+\beta_i,
 &j&=1,2,3,\\
 r_i(p;c)&=W_{i,o}g_{i,3}+b_{i,o}
                +U_{i,T}T_i(p;c)+U_{i,g}g(c).
\end{aligned}
\end{equation}
The hidden vectors $g_{i,j}$ and both modulation vectors
$\gamma_i,\beta_i$ have 64 components. The same modulation is used
in all three blocks. The final linear layer combines the hidden,
local, and global features to produce $r_i(p;c)\in\mathbb R^{25}$.
We write this output as $r_{k,i}(p)$ when the update index is explicit.
Different coupling layers have separate predictor weights and channel
gates; those weights are reused at all three registration updates.
Figure~\ref{fig:pairarch-conditioner} brings together the coordinate,
local-feature, and global-feature inputs to this predictor.

\PairRQSFinalOnly{%
\begin{figure}[htb]
 \centering
 \includegraphics[width=\linewidth,keepaspectratio]{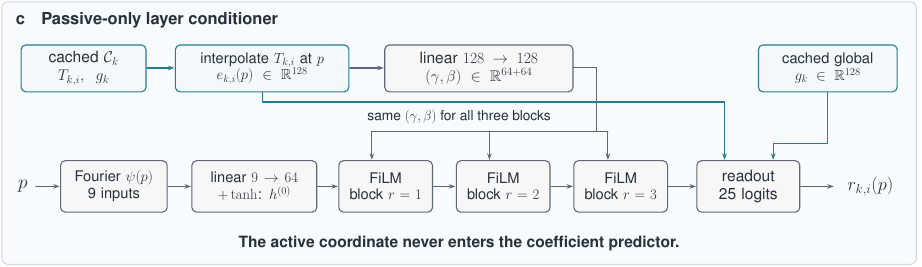}
 \caption{\textbf{Passive-coordinate spline conditioner.} Interpolation
 supplies a local track feature. Its FiLM parameters modulate three
 coordinate-processing blocks, while local and global features also enter
 the 25-logit readout. The active coordinate does not enter this predictor.}
 \label{fig:pairarch-conditioner}
\end{figure}
}

\ifdefined\PairRQSMethodVariant
\begin{figure}[htb]
 \centering
 \includegraphics[width=\linewidth,height=.80\textheight,keepaspectratio]{\PairRQSMethodPath/diagrams/\PairRQSMethodVariant/pair_conditioner.pdf}
 \caption{\textbf{One hyperRQS update: images to continuous coefficients.}
 Shared residual pyramids provide ordered appearance and $5\times5$ local
 correlation evidence. Scale-specific projections fuse it into a
 $128\times16\times16$ lattice. Global pooling and active-axis averaging
 produce the cached global vector and passive tracks. During map evaluation,
 the passive coordinate selects a local track feature and drives the
 width-64 FiLM conditioner, yielding 25 spline logits.}
 \label{fig:pairarch-conditioner}
\end{figure}
\fi

\subsection{Iterative registration and unsupervised training}
\label{sec:pairarch-k3}

We use three weight-shared registration updates, following the
progressive alignment strategy of recursive cascaded
registration~\cite{pairarchzhao2019}. Starting with
$\Phi_0=\mathrm{Id}$ and $W_0=M$, update $k$ builds
$\mathcal C_k$ from $(F,W_{k-1})$ and predicts $\delta_k$ through
\cref{eq:pairarch-coupling}. The cumulative maps and registered images are
\begin{equation}
 \Phi_k=\Phi_{k-1}\circ\delta_k,\qquad
 W_k=M\circ\Phi_k,\qquad k=1,2,3.
 \label{eq:pairarch-k3}
\end{equation}
The fixed-image feature pyramid is computed once and cached for all
three updates. At every pixel center $x$ of the fixed grid, the
intensity of $W_k$ is obtained by evaluating the continuous map
$\Phi_k(x)$ and bilinearly sampling the original moving image $M$
at that location. The cumulative map is composed as a continuous
function rather than resampled as a displacement field. Each
rendered image therefore requires only one intensity interpolation
from $M$, instead of successive interpolations of previously warped
images. The encoder processes $W_1$ and $W_2$ to construct the next
image-pair contexts (Figure~\ref{fig:pairarch-k3}).

For training stability, a learned scalar gate multiplies each
coupling's raw spline coefficient vector in updates two and three:
\begin{equation}
 \vartheta_{k,i}(p)=s_{k,i}r_{k,i}(p),\qquad
 s_{k,i}=
 \begin{cases}
  1,&k=1,\\
  \operatorname{sigmoid}(\rho_i),&k=2,3.
 \end{cases}
 \label{eq:pairarch-scaling}
\end{equation}
Updates two and three share the eight parameters $\rho_i$, initialized
to give $s_{k,i}=0.1$. The three updates are trained
jointly, with equal image-matching weights on $\Phi_1,\Phi_2,\Phi_3$;
the loss terms are specified in \cref{sec:exp-implementation}.

\PairRQSFinalOnly{%
\begin{figure}[htb]
 \centering
 \includegraphics[width=\linewidth,keepaspectratio]{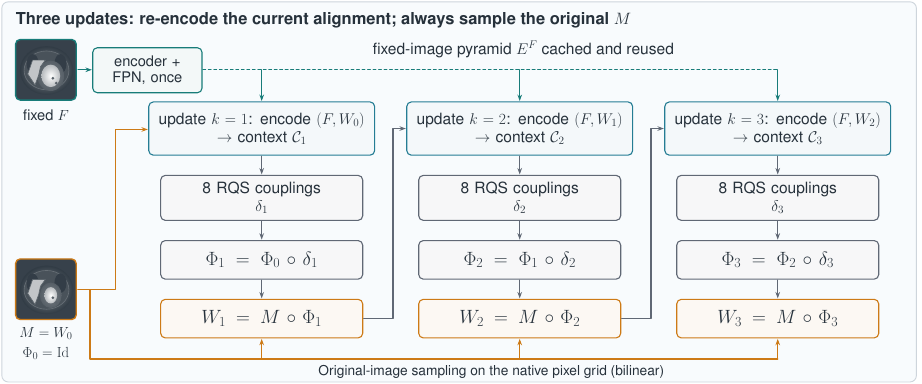}
 \caption{\textbf{Three image-reencoded updates.} Each context defines an
 eight-coupling update. The cumulative map samples the original moving
 image, and the resulting alignment is re-encoded for the next update.
 The fixed pyramid is cached once. Encoder and conditioner weights are
 shared across updates. Cardiac thumbnails are schematic.}
 \label{fig:pairarch-k3}
\end{figure}
}

After the three contexts have been stored, the forward and inverse
maps are
\[
 \Phi_3=\delta_1\circ\delta_2\circ\delta_3,\qquad
 \Phi_3^{-1}=\delta_3^{-1}\circ\delta_2^{-1}\circ\delta_1^{-1}.
\]
Thus forward evaluation applies updates 3, 2, and 1; inverse
evaluation applies $\delta_1^{-1},\delta_2^{-1},\delta_3^{-1}$,
reversing the eight couplings within each inverse update. Both
directions use the same stored contexts, with no further image
encoding. The resulting continuous bijection can be evaluated at
any coordinate in $\Omega$ and inverted analytically. At
differentiable points, its Jacobian determinant is the product of
the 24 positive active-coordinate spline derivatives.

\paragraph{Unsupervised training.}
Let $\theta$ collect the encoder, feature-fusion, conditioner, and gate
parameters. Each training pair is processed by all three updates, using
the same $\theta$. The image-matching term equally supervises the three
registered images:
\begin{equation}
 \mathcal L_{\mathrm{image}}
   =\frac13\sum_{k=1}^{3}\mathcal D(F,M\circ\Phi_k),\qquad
 \mathcal D=\frac13\bigl(
    \mathcal D_{\mathrm{LNCC}}+\mathcal D_{\mathrm{MIND}}
    +\mathcal D_{\mathrm{NGF}}\bigr).
 \label{eq:hyperrqs-image-training}
\end{equation}
Here the three discrepancies compare local intensity correlation,
neighborhood structure, and gradient orientation. We minimize the
minibatch average of
\begin{equation}
 \begin{aligned}
 \mathcal L_t={}&\mathcal L_{\mathrm{image}}
       +\lambda_s\mathcal L_{\mathrm{smooth}}
       +\lambda_f(t)\mathcal L_{\mathrm{freq}}\\
       &+\chi_t\bigl(\mathcal L_{\mathrm{triplet}}
                   +\lambda_c(t)\mathcal L_{\mathrm{path}}\bigr).
 \end{aligned}
 \label{eq:hyperrqs-training-objective}
\end{equation}
The smoothness and local frequency terms act on the final prediction.
For three cine frames, $\mathcal L_{\mathrm{triplet}}$ matches each of
the three image pairs, while $\mathcal L_{\mathrm{path}}$ compares the
images obtained along direct and composed registration paths.
The indicator $\chi_t$ is one every fourth optimizer step and zero
otherwise. Gradients propagate through the three RQS updates, image
sampling, and image re-encoding to jointly optimize $\theta$. Training
uses image information alone; segmentation masks do not enter the
objective. The loss definitions, weights, sampling scheme, and optimizer
are specified in \cref{sec:exp-implementation}.

\ifdefined\PairRQSMethodVariant
\begin{figure}[htb]
 \centering
 \includegraphics[width=\linewidth,height=.80\textheight,keepaspectratio]{\PairRQSMethodPath/diagrams/\PairRQSMethodVariant/k3_reencoding.pdf}
 \caption{\textbf{K3 construction and cached coordinate evaluation.}
 Three updates share the encoder and coupling conditioners. The fixed
 pyramid is cached once; each new moving-image state is rendered from
 the original moving image and re-encoded. Construction order is 1--2--3,
 whereas evaluating the composed sampling map applies the cached updates
 in order 3--2--1. Analytic inversion uses the same caches in order
 1--2--3, with inverse couplings. Logit scaling is shared by updates two
 and three.}
 \label{fig:pairarch-k3}
\end{figure}
\fi

%% file: experiments_acdc_20261030/experiments_section.tex
% Independent section: direct results are completed before refined results.
\providecommand{\PairRQSExperimentPath}{experiments_acdc_20261030}
\input{\PairRQSExperimentPath/results_numbers}

\section{Cardiac registration experiments}
\label{sec:exp-acdc}

hyperRQS combines accurate image-conditioned prediction with an explicit
continuous coordinate map. We first compare direct predictions in registration
accuracy and geometry, then evaluate every initializer under the same image-only
refinement algorithm.

\subsection{Dataset, baseline methods, and evaluation}
\label{sec:exp-protocol}

\paragraph{Dataset and preprocessing.}
We use the 100 annotated subjects of the Automatic Cardiac Diagnosis
Challenge (ACDC) dataset~\cite{expbernard2018}, covering five diagnostic
groups. Following VR-Net~\cite{expjia2022}, we register end-systolic (ES)
images to end-diastolic (ED) images at basal, mid-ventricular, and apical
slice positions. These positions are selected at the 20th, 50th, and 80th
percentiles of the eligible slice range, using the same indices for both
phases and all methods. Images are resampled to $1.8\times1.8$~mm in-plane
spacing, normalized to $[0,1]$ per volume, and cropped to $128\times128$
around the ED/ES segmentation foreground centroid. All methods use the
same preprocessed images, with bilinear image warping and nearest-neighbor
label warping on pixel-center grids. Training uses the available cine
frames at these three positions, paired with ED. Masks are used for crop
localization, checkpoint selection, and evaluation, but not as network
inputs or in training and refinement losses.

We repeat the experiment on five diagnosis-stratified splits (A--E), each
with 40 training, 10 validation, and 50 heldout subjects. Subjects are
disjoint within each split, and each heldout set contains 150 ES-to-ED
pairs. Checkpoints are selected by validation Macro Dice, with surface
distances breaking numerical ties. Heldout performance is also monitored
during development.

\paragraph{Baseline methods.}
We compare with two classical methods, ANTs
SyN~\cite{expavants2008} and diffeomorphic Demons~\cite{expvercauteren2009},
and four learning-based methods: VoxelMorph~\cite{expbalakrishnan2019}, the
two-image Siamese motion branch~\cite{expqiu2018},
GSMorph~\cite{expdou2023}, and VR-Net~\cite{expjia2022}.
The Siamese network uses only its registration branch. All learning-based
baselines are retrained on each split.
VR-Net follows the two-dimensional R-L1-$3\times2$ configuration with
SAD and flow regularization. It is trained with Adam, an initial learning
rate of $10^{-4}$, batch size 10, and 20,000 updates, with learning-rate
decay after 10,000 updates. VoxelMorph uses MSE and quadratic
flow-gradient regularization; the Siamese branch uses MSE and a
normalized-offset Huber penalty. GSMorph combines MSE and $L^1$
smoothness through layer-wise gradient projection. These three baselines
are trained for 100 epochs with batch size 16.
Classical smoothing parameters are selected on validation from the same
three-candidate grids in every split.

\paragraph{Evaluation metrics.}
Registration accuracy is measured by comparing the warped ES segmentation
with the ED segmentation for the left-ventricular cavity (LV),
left-ventricular myocardium (Myo), and right-ventricular cavity (RV).
For a region with ED mask $A$ and warped ES mask $B$, the Dice score is
\[
 \operatorname{Dice}(A,B)=\frac{2|A\cap B|}{|A|+|B|}.
\]
For each boundary point in $A$ or $B$, we compute the shortest Euclidean
distance to the other region's boundary, in millimeters. Let $D(A,B)$
collect these distances in both directions. The Hausdorff distance (HD),
95th-percentile Hausdorff distance (HD95), and average symmetric surface
distance (ASSD) are
\[
 \operatorname{HD}=\max D,\qquad
 \operatorname{HD95}=Q_{0.95}(D),\qquad
 \operatorname{ASSD}=\frac{1}{|D|}\sum_{d\in D}d,
\]
where $Q_{0.95}$ denotes the 95th percentile. Dice is reported as a
percentage. Higher Dice and lower
boundary distances indicate better registration. Background is excluded.
Regions absent from both masks are omitted; one-sided absence receives
Dice zero. Boundary distances are computed when both regions are present.

Topology is evaluated using the percentage of grid points with a negative
Jacobian determinant $J=\det D\Phi$, the minimum determinant, and the mean
$\|\nabla J\|_1$. The last metric is the grid average of
$|D_xJ|+|D_yJ|$, where $D_x,D_y$ are finite differences in pixel units.
For refined maps, we also
report the percentage of grid points where any of the four one-sided
Jacobian determinants is nonpositive~\cite{expliu2023digital}.

Metrics are averaged over slices within each patient and region, then over
patients. Macro scores equally weight LV, Myo, and RV. We report the mean
and standard deviation across the five splits. For paired method
differences, 95\% confidence intervals use 4,000 patient-level bootstrap
resamples, keeping repeated observations of each patient together across
splits.

\subsection{Training hyperRQS}
\label{sec:exp-implementation}

\paragraph{Image matching and smoothness.}
We train the network end to end using
\eqref{eq:hyperrqs-training-objective}. The LNCC discrepancy is one minus
the mean squared local correlation over $9\times9$ windows. The MIND-style
term is the mean squared difference between four-neighbor self-similarity
descriptors~\cite{pairarchheinrich2012}, computed from $3\times3$ patch
distances and normalized by their local mean. NGF compares the orientation
of Sobel image gradients, with contrast-sign invariance and stabilization
parameter $0.02$~\cite{pairarchhaber2006}. The three terms receive equal
weight at every registration update, as in
\eqref{eq:hyperrqs-image-training}.
For the final displacement $u=128(\Phi_3-\mathrm{Id})$ in pixel units,
\[
 \mathcal L_{\mathrm{smooth}}
 =\frac12\left\{\operatorname{mean}\bigl[(D_xu)^2\bigr]
                   +\operatorname{mean}\bigl[(D_yu)^2\bigr]\right\},
\]
where the means run over displacement components and neighboring pixels,
and $D_x,D_y$ are forward differences.

\paragraph{Local frequency matching.}
We use a patchwise variant of focal frequency loss~\cite{pairarchjiang2021}.
Overlapping $16\times16$ patches with stride 8 are independently
standardized to zero mean and unit variance, using $10^{-6}$ in the
denominator, and multiplied by a two-dimensional Hann window before the
unnormalized discrete Fourier transform. If $\Delta_{P,\omega}$ is the
complex spectral difference between corresponding patches of $M\circ\Phi_3$
and $F$, then
\[
 \mathcal L_{\mathrm{freq}}
 =\operatorname{mean}_{P,\,\omega\ne0}
      w_{P,\omega}|\Delta_{P,\omega}|^2.
\]
The weights are proportional to the detached residual magnitudes,
normalized by their mean within each patch. The zero-frequency component
is excluded. This term emphasizes local spectral mismatches while
preserving their phase information.

\paragraph{Temporal image-path consistency.}
For three frames $I_a,I_b,I_c$ from the same slice, let
$T_{ab}=\Phi_\theta(I_b,I_a)$ sample $I_a$ on the grid of $I_b$;
define $T_{bc}$ and $T_{ac}$ analogously. All three pairs contribute
image-matching losses, and the direct and composed paths from the grid
of $I_c$ into $I_a$ are compared through
\begin{align*}
 \mathcal L_{\mathrm{triplet}}
 &=\frac13\sum_{(i,j)\in\{(a,b),(b,c),(a,c)\}}
           \mathcal D(I_j,I_i\circ T_{ij}),\\
 \mathcal L_{\mathrm{path}}
 &=\operatorname{mean}_{x}
    \rho\!\left(I_a\bigl(T_{ab}(T_{bc}(x))\bigr)
                      -I_a\bigl(T_{ac}(x)\bigr)\right),
\end{align*}
where $\rho(r)=r^2/2$ for $|r|\le1$ and $|r|-1/2$ otherwise
(Smooth L1). These losses use the final three-update maps for each pair.
Only training uses three frames; prediction takes one fixed--moving pair.

\paragraph{Sampling and optimization.}
All five hyperRQS models are trained from scratch with Adam, effective
batch size 16, gradient clipping at norm 5, and an upper budget of 100
epochs. A 100-epoch cosine schedule decreases the learning rate from
$10^{-3}$ to $5\times10^{-5}$. Validation is performed after every
epoch to select the checkpoint. Half of each minibatch consists of ED/ES
frames paired with ED, and half consists of other cine frames paired with
ED. A shared random affine transform is applied to all images in a pair
or triplet, with rotation in $[-10^\circ,10^\circ]$, translation up to
8 pixels per axis, and scale in $[0.95,1.05]$.
We set $\lambda_s=0.01$. The frequency weight increases linearly from
zero to $0.01$ over the first 2,050 optimizer steps. Temporal losses are
evaluated every fourth step: the triplet image term has weight 1, and
$\lambda_c$ increases from zero to $0.02$ over 1,230 steps after an initial
1,230-step warmup. The gaps between consecutive triplet frames are 1, 2,
and 4 frames during successive thirds of the training schedule.
The Siamese, VoxelMorph, GSMorph, and hyperRQS runs share the affine
augmentation; VR-Net retains its published-guidance training schedule
and all-cine sampling.

\subsection{Direct prediction: registration and geometry}
\label{sec:exp-direct}

hyperRQS achieves the highest mean Macro Dice and the lowest mean HD,
HD95, and ASSD among the six reproduced comparators
(Table~\ref{tab:exp-before}). Direct Macro Dice is
\OursDirectDice{}$\pm$\OursDirectDiceSD{}\%, compared with
\VMDirectDice{}$\pm$\VMDirectDiceSD{}\% for VoxelMorph and
\VRDirectDice{}$\pm$\VRDirectDiceSD{}\% for VR-Net.
Paired improvements are \VMDirectGain{} percentage points over VoxelMorph
(95\% cluster interval \VMDirectLow{}--\VMDirectHigh{}) and
\VRDirectGain{} points over VR-Net (\VRDirectLow{}--\VRDirectHigh{}).
Mean surface distances are \OursDirectHD{}~mm HD,
\OursDirectHDninetyfive{}~mm HD95, and \OursDirectASSD{}~mm ASSD.

\input{\PairRQSExperimentPath/tables/comparison_before}

\paragraph{Native-map geometry.}
For a fixed pair-specific context, hyperRQS evaluates its Jacobian
determinant as the product of the 24 positive active-coordinate RQS
derivatives. Its native geometry entries in Table~\ref{tab:exp-before}
use this analytical value, not a raster difference. All
\AnalyticQueryCount{} native-grid queries have positive determinants;
the minimum is \AnalyticMinimum{}. The passive-track lookup is piecewise
linear, so derivatives refer to its differentiable pieces with context
held fixed. Dense-map comparators use central finite differences;
the table caption identifies this representation-dependent distinction.

\begin{figure}[H]
 \centering
 \includegraphics[width=.82\linewidth]{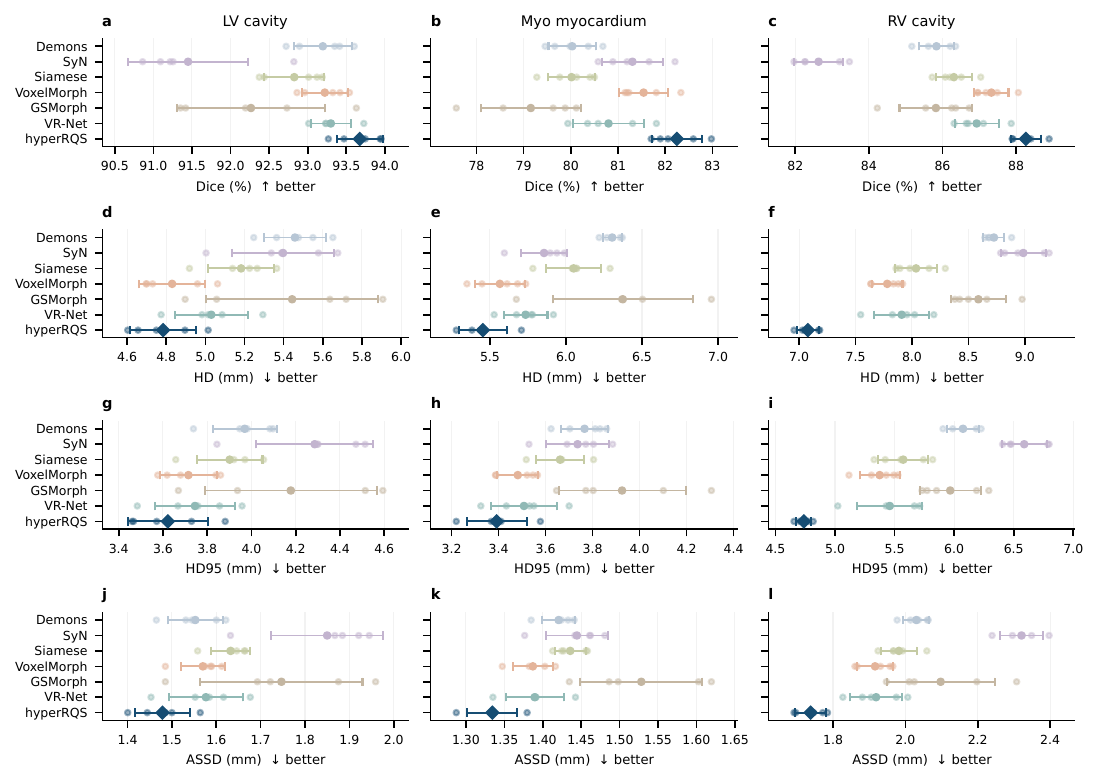}
 \caption{\textbf{Regional registration accuracy from direct predictions.}
 Columns: LV, Myo, RV. Rows: Dice (higher is better), HD, HD95, ASSD
 (lower is better). Small points are five split means; large markers show
 their mean $\pm$ sample SD. Diamonds identify hyperRQS. Axes are panel-specific.}
 \label{fig:exp-direct-regions}
\end{figure}

\begin{figure}[htb]
 \centering
 \includegraphics[width=\linewidth]{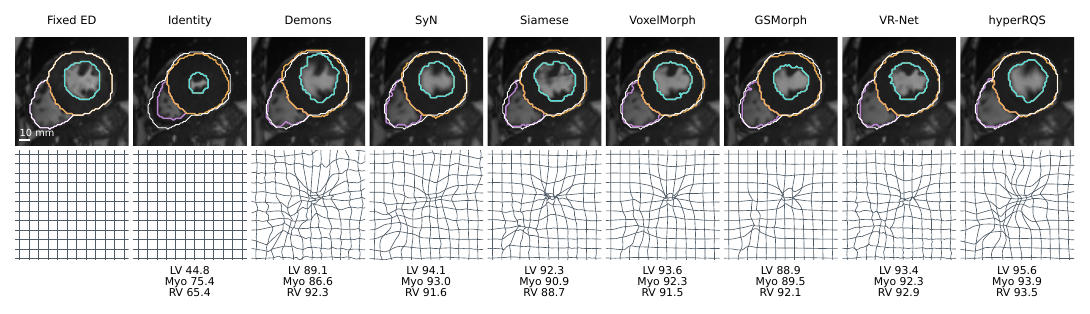}
 \caption{\textbf{A high-accuracy direct registration across all three regions.}
 Top: warped ES, fixed foreground boundary (white), and warped LV/Myo/RV
 contours (cyan/orange/purple). Bottom: deformation grids and regional Dice
 (percent). Selection maximizes the weakest regional hyperRQS Dice across
 A--E, with mean Dice breaking ties. This is a best-case illustration.
 Every method uses the same crop; the scale bar is 10~mm.}
 \label{fig:exp-direct-case}
\end{figure}

\subsection{Image-only refinement: registration and geometry}
\label{sec:exp-refinement}

\paragraph{Matched case-specific refinement.}
For each two-dimensional pair, we optimize the 8,192 values of a fresh
zero-initialized $2\times64\times64$ stationary velocity field. Five
scaling-and-squaring steps give $\psi_v$ and
$\Phi_{\mathrm{ref}}=\Phi_0\circ\psi_v$; network weights remain frozen.
The feature-free objective equally weights LNCC, MIND, and NGF, with
smoothness ($0.01$), velocity anchoring ($0.001$), and a determinant barrier
(floor $0.01$, weight 1). Every initializer uses at most 40 Adam proposal
actions, learning rate $0.02$ (maximum $0.1$), and image-only acceptance
and plateau stopping. Masks evaluate only the frozen outputs.

\input{\PairRQSExperimentPath/tables/comparison_after}

\paragraph{Registration after refinement.}
Refinement increases hyperRQS Macro Dice from \OursDirectDice{}\% to
\OursRefinedDice{}\%, decreases HD95 from \OursDirectHDninetyfive{} to
\OursRefinedHDninetyfive{}~mm, and decreases ASSD from \OursDirectASSD{}
to \OursRefinedASSD{}~mm. hyperRQS retains the best mean Macro Dice and
all three aggregate surface distances after every comparator is refined
by the same procedure (Table~\ref{tab:exp-after}). The paired Dice advantage
is \VMRefinedGain{} points over refined VoxelMorph (95\% interval
\VMRefinedLow{}--\VMRefinedHigh{}) and \VRRefinedGain{} points over
refined VR-Net (\VRRefinedLow{}--\VRRefinedHigh{}).
Full HD changes from \OursDirectHD{} to \OursRefinedHD{}~mm, showing a
small increase in the most extreme discrepancy alongside improvements
in overlap, robust distance, and average distance.

\begin{figure}[H]
 \centering
 \includegraphics[width=.82\linewidth]{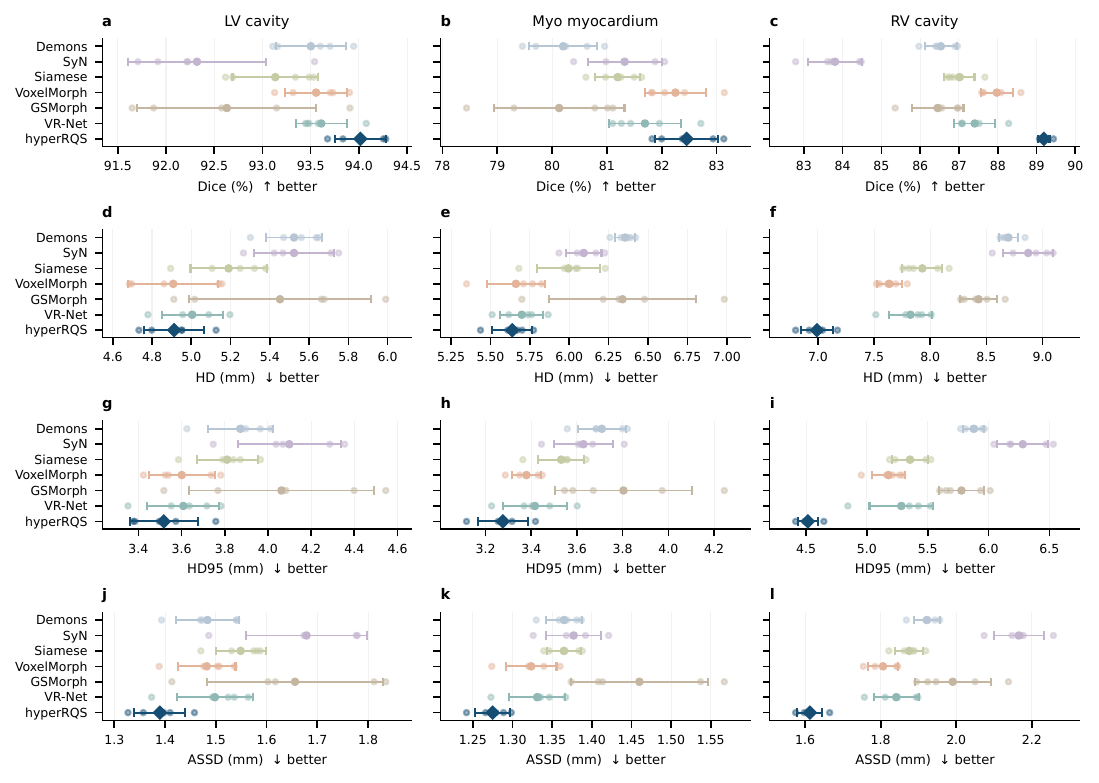}
 \caption{\textbf{Regional registration accuracy after common refinement.}
 Columns, rows, units, and markers follow Figure~\ref{fig:exp-direct-regions}:
 five split means and their mean $\pm$ sample SD, with diamonds for hyperRQS.
 Each method initializes the same image-only SVF solver.}
 \label{fig:exp-refined-regions}
\end{figure}

\paragraph{Prediction as initialization.}
Changing only the initial map from identity to hyperRQS raises refined Macro
Dice from \IdentityRefinedDice{}\% to \OursRefinedDice{}\%, a
\InitializationGainPP{}-point gain under the same 40-action cap.
Table~\ref{tab:exp-after} also evaluates every refined raster with common
central finite differences and the four-direction digital
criterion~\cite{expliu2023digital}, distinct from the original analytical
hyperRQS determinant.

\begin{figure}[H]
 \centering
 \includegraphics[width=\linewidth]{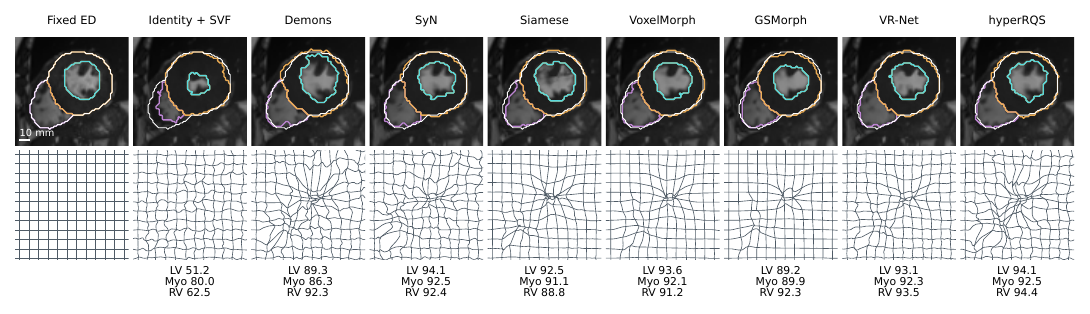}
 \caption{\textbf{The same case after matched image-only refinement.}
 Case and crop are unchanged from Figure~\ref{fig:exp-direct-case}, without
 reselection. Identity + SVF refines without a prediction. All initializers
 share the image-only solver and action cap. Contours, grids, Dice labels,
 and scale follow Figure~\ref{fig:exp-direct-case}.}
 \label{fig:exp-refined-case}
\end{figure}

\Needspace{5\baselineskip}
\subsection{Computational efficiency}
\label{sec:exp-efficiency}

hyperRQS has approximately 3.084 million parameters. On the common NVIDIA
L40 benchmark, prediction takes 74.71~ms for hyperRQS, 7.11~ms for VR-Net,
and 1.10~ms for VoxelMorph (Table~\ref{tab:exp-efficiency}). Loading,
refinement, and evaluation are excluded. hyperRQS exchanges additional
prediction computation for higher registration accuracy and an explicitly
evaluable, invertible coordinate representation.
\input{\PairRQSExperimentPath/tables/efficiency}

%% file: experiments_acdc_20261030/results_numbers.tex
% Generated exclusively from frozen result packets.
\providecommand{\OursDirectDice}{88.06}
\providecommand{\OursDirectDiceSD}{0.23}
\providecommand{\OursDirectHD}{5.77}
\providecommand{\OursDirectHDSD}{0.10}
\providecommand{\OursDirectHDninetyfive}{3.92}
\providecommand{\OursDirectHDninetyfiveSD}{0.08}
\providecommand{\OursDirectASSD}{1.52}
\providecommand{\OursDirectASSDSD}{0.03}
\providecommand{\OursRefinedDice}{88.55}
\providecommand{\OursRefinedDiceSD}{0.24}
\providecommand{\OursRefinedHD}{5.85}
\providecommand{\OursRefinedHDSD}{0.09}
\providecommand{\OursRefinedHDninetyfive}{3.77}
\providecommand{\OursRefinedHDninetyfiveSD}{0.08}
\providecommand{\OursRefinedASSD}{1.43}
\providecommand{\OursRefinedASSDSD}{0.02}
\providecommand{\VRDirectDice}{87.01}
\providecommand{\VRDirectDiceSD}{0.37}
\providecommand{\VRDirectHD}{6.22}
\providecommand{\VRDirectHDSD}{0.15}
\providecommand{\VRDirectHDninetyfive}{4.24}
\providecommand{\VRDirectHDninetyfiveSD}{0.15}
\providecommand{\VRDirectASSD}{1.63}
\providecommand{\VRDirectASSDSD}{0.05}
\providecommand{\VRRefinedDice}{87.57}
\providecommand{\VRRefinedDiceSD}{0.29}
\providecommand{\VRRefinedHD}{6.18}
\providecommand{\VRRefinedHDSD}{0.12}
\providecommand{\VRRefinedHDninetyfive}{4.10}
\providecommand{\VRRefinedHDninetyfiveSD}{0.12}
\providecommand{\VRRefinedASSD}{1.56}
\providecommand{\VRRefinedASSDSD}{0.04}
\providecommand{\VMDirectDice}{87.36}
\providecommand{\VMDirectDiceSD}{0.20}
\providecommand{\VMDirectHD}{6.06}
\providecommand{\VMDirectHDSD}{0.11}
\providecommand{\VMDirectHDninetyfive}{4.19}
\providecommand{\VMDirectHDninetyfiveSD}{0.07}
\providecommand{\VMDirectASSD}{1.62}
\providecommand{\VMDirectASSDSD}{0.02}
\providecommand{\VMRefinedDice}{87.93}
\providecommand{\VMRefinedDiceSD}{0.24}
\providecommand{\VMRefinedHD}{6.07}
\providecommand{\VMRefinedHDSD}{0.13}
\providecommand{\VMRefinedHDninetyfive}{4.05}
\providecommand{\VMRefinedHDninetyfiveSD}{0.08}
\providecommand{\VMRefinedASSD}{1.54}
\providecommand{\VMRefinedASSDSD}{0.03}
\providecommand{\IdentityRefinedDice}{68.38}
\providecommand{\InitializationGainPP}{20.17}
\providecommand{\AnalyticQueryCount}{12,288,000}
\providecommand{\AnalyticMinimum}{0.00156}
\providecommand{\UniqueHeldoutSubjects}{98}
\providecommand{\VRDirectGain}{1.05}
\providecommand{\VRDirectLow}{0.45}
\providecommand{\VRDirectHigh}{1.83}
\providecommand{\VMDirectGain}{0.70}
\providecommand{\VMDirectLow}{0.16}
\providecommand{\VMDirectHigh}{1.29}
\providecommand{\VRRefinedGain}{0.98}
\providecommand{\VRRefinedLow}{0.46}
\providecommand{\VRRefinedHigh}{1.64}
\providecommand{\VMRefinedGain}{0.62}
\providecommand{\VMRefinedLow}{0.16}
\providecommand{\VMRefinedHigh}{1.15}

%% file: experiments_acdc_20261030/tables/comparison_before.tex
\begin{table}[H]
\centering\small
\setlength{\tabcolsep}{3pt}
\caption{Direct registration before refinement. (a) Regional and Macro Dice (percent), and mean surface distances (mm). (b) Geometry on the full image grid. Entries are equal-weight means $\pm$ sample SD of five split means; minima are cohort minima. Best registration means are bold. hyperRQS geometry uses analytical RQS derivatives; dense-map baselines use central finite differences. These native-representation estimators are not interchangeable. Gradient magnitudes are per pixel; smaller $\|\nabla J\|_1$ alone does not indicate better registration.}
\label{tab:exp-before}
\textbf{(a) Registration}\par\smallskip
\resizebox{\linewidth}{!}{%
\begin{tabular}{lrrrrrrr}
\hline
Method & LV & Myo & RV & Macro & HD & HD95 & ASSD \\
\hline
Identity & 66.60 $\pm$ 0.85 & 54.28 $\pm$ 0.99 & 68.76 $\pm$ 0.55 & 63.21 $\pm$ 0.55 & 12.11 $\pm$ 0.15 & 9.94 $\pm$ 0.13 & 4.74 $\pm$ 0.08 \\
Demons & 93.20 $\pm$ 0.37 & 80.03 $\pm$ 0.50 & 85.84 $\pm$ 0.48 & 86.35 $\pm$ 0.14 & 6.83 $\pm$ 0.04 & 4.60 $\pm$ 0.06 & 1.67 $\pm$ 0.02 \\
SyN & 91.45 $\pm$ 0.78 & 81.31 $\pm$ 0.64 & 82.63 $\pm$ 0.66 & 85.13 $\pm$ 0.56 & 6.75 $\pm$ 0.18 & 4.87 $\pm$ 0.16 & 1.87 $\pm$ 0.07 \\
Siamese & 92.83 $\pm$ 0.39 & 80.01 $\pm$ 0.50 & 86.31 $\pm$ 0.50 & 86.38 $\pm$ 0.32 & 6.42 $\pm$ 0.15 & 4.38 $\pm$ 0.13 & 1.68 $\pm$ 0.03 \\
VoxelMorph & 93.22 $\pm$ 0.30 & 81.54 $\pm$ 0.52 & 87.33 $\pm$ 0.46 & 87.36 $\pm$ 0.20 & 6.06 $\pm$ 0.11 & 4.19 $\pm$ 0.07 & 1.62 $\pm$ 0.02 \\
GSMorph & 92.26 $\pm$ 0.95 & 79.15 $\pm$ 1.06 & 85.82 $\pm$ 0.99 & 85.75 $\pm$ 0.67 & 6.80 $\pm$ 0.23 & 4.69 $\pm$ 0.24 & 1.79 $\pm$ 0.11 \\
VR-Net & 93.30 $\pm$ 0.26 & 80.80 $\pm$ 0.75 & 86.93 $\pm$ 0.60 & 87.01 $\pm$ 0.37 & 6.22 $\pm$ 0.15 & 4.24 $\pm$ 0.15 & 1.63 $\pm$ 0.05 \\
hyperRQS & \textbf{93.67 $\pm$ 0.30} & \textbf{82.25 $\pm$ 0.53} & \textbf{88.26 $\pm$ 0.41} & \textbf{88.06 $\pm$ 0.23} & \textbf{5.77 $\pm$ 0.10} & \textbf{3.92 $\pm$ 0.08} & \textbf{1.52 $\pm$ 0.03} \\
\hline
\end{tabular}}
\par\medskip\textbf{(b) Topology}\par\smallskip
\begin{tabular}{lrrr}
\hline
Method & $J<0$ (\%) & $\min J$ & Mean $\|\nabla J\|_1$ \\
\hline
Identity & 0.00000 $\pm$ 0.00000 & 1 & 0 $\pm$ 0 \\
Demons & 0.00015 $\pm$ 0.00013 & -0.0767 & 0.302 $\pm$ 0.0055 \\
SyN & 0.00000 $\pm$ 0.00000 & 0.0301 & 0.116 $\pm$ 0.022 \\
Siamese & 0.52481 $\pm$ 0.04214 & -3.62 & 0.137 $\pm$ 0.003 \\
VoxelMorph & 0.26517 $\pm$ 0.04805 & -2.54 & 0.0974 $\pm$ 0.002 \\
GSMorph & 0.54901 $\pm$ 0.27025 & -9.12 & 0.0826 $\pm$ 0.04 \\
VR-Net & 0.27008 $\pm$ 0.03746 & -3.02 & 0.211 $\pm$ 0.0023 \\
hyperRQS & 0.00000 $\pm$ 0.00000 & 0.00156 & 0.0757 $\pm$ 0.014 \\
\hline
\end{tabular}
\end{table}

%% file: experiments_acdc_20261030/tables/comparison_after.tex
\begin{table}[H]
\centering\small
\setlength{\tabcolsep}{3pt}
\caption{Image-only residual-SVF refinement. (a) Dice (percent) and surface distances (mm). (b) Full-grid raster geometry. Entries are means $\pm$ sample SD over five split means; minima are cohort minima. Best registration means are bold. All maps use common central finite differences; four-direction reports sites with any nonpositive one-sided determinant. Identity + SVF uses the common 40-action cap without prediction. Gradient magnitudes are per pixel.}
\label{tab:exp-after}
\textbf{(a) Registration}\par\smallskip
\resizebox{\linewidth}{!}{%
\begin{tabular}{lrrrrrrr}
\hline
Method & LV & Myo & RV & Macro & HD & HD95 & ASSD \\
\hline
Identity + SVF & 71.51 $\pm$ 0.87 & 59.70 $\pm$ 1.04 & 73.94 $\pm$ 0.50 & 68.38 $\pm$ 0.62 & 12.04 $\pm$ 0.18 & 9.40 $\pm$ 0.15 & 3.98 $\pm$ 0.08 \\
Demons & 93.50 $\pm$ 0.36 & 80.20 $\pm$ 0.63 & 86.53 $\pm$ 0.41 & 86.75 $\pm$ 0.21 & 6.86 $\pm$ 0.04 & 4.49 $\pm$ 0.07 & 1.59 $\pm$ 0.02 \\
SyN & 92.32 $\pm$ 0.72 & 81.32 $\pm$ 0.67 & 83.80 $\pm$ 0.69 & 85.82 $\pm$ 0.53 & 6.83 $\pm$ 0.16 & 4.67 $\pm$ 0.16 & 1.74 $\pm$ 0.07 \\
Siamese & 93.13 $\pm$ 0.44 & 81.20 $\pm$ 0.41 & 87.01 $\pm$ 0.39 & 87.11 $\pm$ 0.32 & 6.37 $\pm$ 0.17 & 4.23 $\pm$ 0.11 & 1.60 $\pm$ 0.03 \\
VoxelMorph & 93.56 $\pm$ 0.32 & 82.25 $\pm$ 0.55 & 87.98 $\pm$ 0.41 & 87.93 $\pm$ 0.24 & 6.07 $\pm$ 0.13 & 4.05 $\pm$ 0.08 & 1.54 $\pm$ 0.03 \\
GSMorph & 92.63 $\pm$ 0.93 & 80.13 $\pm$ 1.19 & 86.46 $\pm$ 0.66 & 86.40 $\pm$ 0.69 & 6.74 $\pm$ 0.27 & 4.55 $\pm$ 0.25 & 1.70 $\pm$ 0.10 \\
VR-Net & 93.61 $\pm$ 0.27 & 81.69 $\pm$ 0.65 & 87.41 $\pm$ 0.52 & 87.57 $\pm$ 0.29 & 6.18 $\pm$ 0.12 & 4.10 $\pm$ 0.12 & 1.56 $\pm$ 0.04 \\
hyperRQS & \textbf{94.02 $\pm$ 0.26} & \textbf{82.45 $\pm$ 0.57} & \textbf{89.19 $\pm$ 0.15} & \textbf{88.55 $\pm$ 0.24} & \textbf{5.85 $\pm$ 0.09} & \textbf{3.77 $\pm$ 0.08} & \textbf{1.43 $\pm$ 0.02} \\
\hline
\end{tabular}}
\par\medskip\textbf{(b) Topology}\par\smallskip
\begin{tabular}{lrrrr}
\hline
Method & $J<0$ (\%) & Four-direction $J\leq0$ (\%) & $\min J$ & Mean $\|\nabla J\|_1$ \\
\hline
Identity + SVF & 0.00000 $\pm$ 0.00000 & 0.01574 $\pm$ 0.00088 & 0.0504 & 0.303 $\pm$ 0.005 \\
Demons & 0.00015 $\pm$ 0.00013 & 0.09781 $\pm$ 0.00702 & -0.0461 & 0.411 $\pm$ 0.0074 \\
SyN & 0.00000 $\pm$ 0.00000 & 0.02566 $\pm$ 0.01379 & 0.00269 & 0.352 $\pm$ 0.011 \\
Siamese & 0.43424 $\pm$ 0.02685 & 1.02158 $\pm$ 0.06825 & -2.66 & 0.207 $\pm$ 0.0079 \\
VoxelMorph & 0.22993 $\pm$ 0.03778 & 0.45984 $\pm$ 0.06833 & -2.43 & 0.216 $\pm$ 0.0088 \\
GSMorph & 0.49720 $\pm$ 0.23021 & 0.93260 $\pm$ 0.54535 & -6.24 & 0.171 $\pm$ 0.015 \\
VR-Net & 0.20836 $\pm$ 0.03784 & 0.76969 $\pm$ 0.07519 & -2.57 & 0.263 $\pm$ 0.0094 \\
hyperRQS & 0.00003 $\pm$ 0.00004 & 0.07140 $\pm$ 0.03160 & -0.0127 & 0.325 $\pm$ 0.0069 \\
\hline
\end{tabular}
\end{table}

%% file: experiments_acdc_20261030/tables/efficiency.tex
\begin{table}[H]
\centering\small
\setlength{\tabcolsep}{3pt}
\caption{Prediction on a common NVIDIA L40 GPU: the same 20 split-A pairs, batch size one, five warmups, and synchronized calls. Mean and sample SD are over pairs. Loading, transfers, refinement, and evaluation are excluded. Memory is peak PyTorch allocation, not process reservation.}
\label{tab:exp-efficiency}
\begin{tabular}{lrrr}
\hline
Method & Parameters (M) & Prediction (ms) & Peak allocation (MiB) \\
\hline
hyperRQS & 3.084 & 74.71 $\pm$ 1.20 & 50.1 \\
VoxelMorph & 1.968 & 1.10 $\pm$ 0.02 & 25.9 \\
Siamese & 16.439 & 1.61 $\pm$ 0.05 & 116.0 \\
GSMorph & 1.968 & 1.11 $\pm$ 0.02 & 25.9 \\
VR-Net & 13.587 & 7.11 $\pm$ 0.07 & 69.1 \\
\hline
\end{tabular}
\end{table}

%% file: sections/conclusion.tex
\section{Conclusion}
\label{sec:conclusion}

In this paper, we have developed a mathematical and algorithmic framework for continuous, analytically invertible neural coordinate mappings on $\Omega=[0,1]^2$ based on alternating rational quadratic spline couplings. By transforming the active coordinate solely through the closed-form Gregory--Delbourgo monotone rational spline while predicting the spline knots and positive knot slopes from the passive coordinate, the representation guarantees side-preserving global bijectivity, exact layerwise closed-form inversion without fixed-point iteration or numerical ODE integration, and strictly positive analytical Jacobian determinants at differentiable points. Theoretically, we established finite-depth $C^1(\Omega)$ universal approximation and uniform depth bounds on fixed partitions, and extended the $C^1(\Omega)$ error analysis to passive-dependent moving input knots under explicit conditions on the knot movement speed. We further showed an $O(1)$ versus $\Theta(\ell^{-1})$ bin-count reduction of moving knots over fixed input knots on localized moving deformations, and proved $C^1(\Omega)$ approximation guarantees when exact interpolation is replaced by neural parameter prediction in both instance optimization and data-driven models. On the algorithmic side, we proposed \emph{hyperRQS}, an image-conditioned continuous registration network combining multiscale feature pyramids, passive-coordinate feature tracks, and continuous multi-update composition. Experiments on cardiac cine-MRI registration show that hyperRQS consistently outperforms classical and learning-based baselines both in direct prediction and after test-time refinement.

Several directions follow naturally from this work. Extending the two-dimensional alternating factorization and axial feature-track conditioning to three-dimensional volumetric domains $[0,1]^3$ via cyclic three-axis monotone RQS couplings, in which each active coordinate is conditioned on the remaining two passive coordinates, will enable grid-free, analytically invertible volumetric registration with the same structural bijectivity guarantees. On the theoretical side, deriving joint approximation rates simultaneously in coupling depth, per-layer bin count, and predictor network width, as well as applying moving-knot spline couplings to broader geometric partial differential equations and transport problems, remain promising directions for future study.